\documentclass{article}
\usepackage{microtype,graphicx,booktabs,amsmath,mathtools,amssymb,amsthm}
\usepackage{tikz,pgfplots}
\pgfplotsset{compat=1.17}
\usepackage[hyperfootnotes=false]{hyperref}
\usepackage[preprint]{icml2027}
\hypersetup{pdfsubject={Preprint}}
\usepackage{etoolbox}
\patchcmd{\printAffiliationsAndNotice}{Correspondence to:}{\newline First author email:}{}{\errmessage{Contact label not found}}
\makeatletter
\newcommand{\firstauthoremail}[1]{\gdef\icmlcorrespondingauthor@text{\href{mailto:#1}{\mbox{#1}}}}
\renewcommand{\ICML@preprint}{\textit{Preprint.}}
\makeatother
\usepackage{algorithm,algorithmic}
\usepackage[capitalize,noabbrev]{cleveref}
\newcommand{\zzn}{68}
\newcommand{\zzrev}{78}

\newcommand{\zzblgain}{55.16}
\newcommand{\zzdelta}{1.00}

\newcommand{\zzincrement}{1.81}

\newcommand{\zztoplost}{11.71}

\newcommand{\zzfgap}{0.162}
\newcommand{\zzpair}{357.97}

\newcommand{\zzsame}{2}
\newcommand{\zznet}{68}

\newcommand{\zzthree}{47}

\newcommand{\zzstates}{640,640}
\newcommand{\zztails}{9,621}
\newcommand{\zzbells}{475,306}
\newcommand{\zzpaths}{208,892}
\newcommand{\zzeven}{91,020}
\newcommand{\zzideals}{214}
\newcommand{\zzthresh}{131,289}
\newcommand{\zzinteger}{320,208}
\newcommand{\zzchecks}{282,432}
\newcommand{\zzgood}{123,943}
\newcommand{\zzabove}{8.84}
\newcommand{\zzother}{3.19}
\newcommand{\zzexcess}{55.01}
\newcommand{\zzbuyerr}{2.63}
\newcommand{\zzunread}{52.38}

\newcommand{\zzadmraw}{20}
\newcommand{\zzadmbeta}{1}

\newcommand{\zzbenches}{21}
\newcommand{\zzmaxbench}{0.00451}
\newcommand{\zzsmall}{896}

\newcommand{\zztrivial}{870}
\newcommand{\zznontrivial}{26}
\newcommand{\zzoldgrid}{7}
\newcommand{\zzstress}{300}
\newcommand{\zzgridequal}{102}
\newcommand{\zzgridmean}{0.0020}

\newcommand{\zzexpairs}{8,064}
\newcommand{\zzexcontiguouspairs}{192}
\newcommand{\zzexgap}{1,920}
\newcommand{\zzexunrestricted}{7,771,050}
\newcommand{\zzexcontiguous}{7,769,130}
\newcommand{\zzearlygrid}{858}
\newcommand{\zztrace}{6, 5, 4, and 7}
\newcommand{\zzenters}{8}
\newcommand{\zzfirsthit}{4}
\newcommand{\zzsecondhit}{8}
\newcommand{\zzfirstleft}{3}
\newcommand{\zzfirstright}{2}
\newcommand{\zzfirstset}{4, 5, and 6}
\newcommand{\zznestedset}{7 and 8}
\newcommand{\zzrelaxedset}{8 and 9}

\newcommand{\zzjointnetfive}{59}
\newcommand{\zzjointwonfive}{13}
\newcommand{\zzjointtiedfive}{50}
\newcommand{\zzjointlostfive}{5}
\newcommand{\zzennfive}{13}
\newcommand{\zzennetfive}{56}
\newcommand{\zzoriginalfive}{1.24}
\newcommand{\zzlossfive}{0.37}

\newcommand{\zzblockgainfive}{55.59}

\newcommand{\zzjointwonone}{38}
\newcommand{\zzjointtiedone}{23}
\newcommand{\zzjointlostone}{7}
\newcommand{\zzennone}{63}

\newcommand{\zzoriginalone}{1.72}
\newcommand{\zzlossone}{0.32}
\newcommand{\zzgridwinsone}{5}
\newcommand{\zzgridtiesone}{52}
\newcommand{\zzgridlossone}{11}
\newcommand{\zzpredwinsone}{67}

\newcommand{\zzheldraw}{891}
\newcommand{\zzheldpivot}{905}

\newcommand{\zzheldforecast}{0.005}
\newcommand{\zzbound}{38}
\newcommand{\zzboundnone}{20}
\newcommand{\zzplattmae}{22.09}
\newcommand{\zzrawmae}{64.63}
\newcommand{\zzgogainfive}{51}

\newcommand{\zzidentifiedfive}{1}
\newcommand{\zzeligiblefive}{7}
\newcommand{\zzsuggestedfive}{3}

\newcommand{\zzeligibleone}{6}
\newcommand{\zzsuggestedone}{2}
\newcommand{\zztotalfive}{67}
\newcommand{\zzrecoveryfive}{19}
\newcommand{\zzfractionfive}{28.4}
\newcommand{\zztotalone}{126}
\newcommand{\zzrecoveryone}{32}
\newcommand{\zzfractionone}{25.4}
\newcommand{\zzgorecords}{18,359}
\newcommand{\zzgotargets}{28}
\newcommand{\zzhxrecords}{10,070}

\newcommand{\zzedrecords}{12,557}
\newcommand{\zzedtargets}{32}
\newcommand{\zzmeldrecords}{6,778}
\newcommand{\zzmeldtargets}{7}
\newcommand{\zzreplacementtargets}{39}
\newcommand{\zzpilotrepeats}{128}
\newcommand{\zztwoendsbest}{185/54}
\newcommand{\zztwoendsblock}{41/12}
\newcommand{\zzweightedbest}{587/54}
\newcommand{\zzweightedblock}{391/36}
\newcommand{\zzsixfixed}{6106/2401}
\newcommand{\zzsixadaptive}{6142/2401}

\makeatletter
\let\rowsinput\@@input
\makeatother
\newtheorem{theorem}{Theorem}
\newtheorem{proposition}[theorem]{Proposition}
\newtheorem{lemma}[theorem]{Lemma}
\newcommand{\E}{\mathbb E}

\newcommand{\one}{\mathbf 1}

\definecolor{deepblue}{HTML}{15508B}
\definecolor{brick}{HTML}{B8482B}
\definecolor{teal}{HTML}{00715E}
\icmltitlerunning{The Price of Batching in Top-\texorpdfstring{$k$}{k} Selection}
\begin{document}
\twocolumn[
\icmltitle{The Price of Batching in Top-\texorpdfstring{$k$}{k} Selection}
\icmlsetsymbol{equal}{*}
\icmlsetsymbol{corr}{\textdagger}
\begin{icmlauthorlist}
  \icmlauthor{Xinche Zhang}{bme,brain,equal}
  \icmlauthor{Jinhao Li}{brain,shenyuan,equal}
  \icmlauthor{Yongjian Li}{bme}
  \icmlauthor{Yixuan Liu}{bme}\\[3pt]
  \icmlauthor{Zhiyuan Ma}{bme,brain}
  \icmlauthor{Tianlin Huo}{baai,corr}
  \icmlauthor{Sen Song}{bme,brain,corr}
\end{icmlauthorlist}
\icmlaffiliation{bme}{School of Biomedical Engineering, Tsinghua University, Beijing, China.\enspace}
\icmlaffiliation{brain}{Tsinghua Laboratory of Brain and Intelligence, Tsinghua University, Beijing, China.\enspace}
\icmlaffiliation{shenyuan}{Shenyuan Robotics.\enspace}
\icmlaffiliation{baai}{Beijing Academy of Artificial Intelligence (BAAI), Beijing, China}
\firstauthoremail{zhang-xc24@mails.tsinghua.edu.cn}

\icmlkeywords{adaptivity gap, stochastic probing, top-k selection, active search}
\vskip 0.14in]
\printAffiliationsAndNotice{\textsuperscript{*}Equal contribution.\quad\textsuperscript{\textdagger}Co-corresponding authors.\newline}
\begin{abstract}
A curator can inspect $b$ labels before selecting $k$ items, including items left unchecked. How many positives does the curator lose by requesting labels in batches? Under independence, matching the sequential optimum exactly can require $\lceil b/2\rceil$ batches. Yet the worst expected loss is only of order $\sqrt b$ for one batch and $(b\log b)^{1/4}$ for two. We give sharp leading constants for both and matching rates for every fixed number of batches. Dependence can make the one-batch loss linear even when every observation preserves the ranking. A second batch reduces it to order $b^{2/3}$. We derive a sequential optimum using only ranks and an optimal single batch under independence. In an exploratory replay on \zzn{} targets, recalibrating scores at fixed ranks narrows the mean advantage of sequential inspection over one batch to less than half a hit at both 5\% and 1\% quotas.
\end{abstract}
\section{Introduction}
An editor wants a collection of utterances that express surprise. A classifier ranks the candidates. A reviewer can check as many labels as there are places in the collection. Should the editor send one list for review, or wait for some answers before choosing what to check next?

Imagine checking the last utterance above the cut. If it qualifies, we can set it aside and look one place higher. If it fails, a place opens for the first candidate below the cut. The chance to follow this moving boundary gives feedback value even when we know every item's probability of qualifying.

With a budget of $b$ binary labels, we return $k$ items and earn one hit per positive returned, including unchecked items. How many batches suffice to match sequential inspection? How many hits do we lose with fewer?

\begin{table}[t]
\centering\small
\caption{Worst expected loss in hits relative to sequential inspection as the budget $b$ grows. Both policies know the law. The last column allows dependence if every observation preserves the order of the unread items. The number of batches $r$ is fixed.}
\label{tab:map}
\setlength{\tabcolsep}{3pt}
\begin{tabular}{@{}lll@{}}
\toprule
Batches & Independent labels & Order preserved\\
\midrule
One & $\sim \sqrt{b/(8\pi)}$ & $\sim \sqrt 3\,b/36$\\
Two & $\sim \frac{(b\log b)^{1/4}}{2^{3/4}\sqrt{\pi}}$ & $\Theta(b^{2/3})$\\
$r\ge3$ & $\Theta_r(b^{2^{-r}}(\log b)^{1/2-2^{-r}})$ & open\\
\bottomrule
\end{tabular}
\end{table}

\paragraph{Exact and approximate selection.}
With $k=b$ and $n\ge2b$ candidates, exact matching can require a round for every two inspections. Yet under independence the worst loss from a single batch grows only as the square root of the budget. Each additional round halves the exponent of $b$ (\cref{tab:map}). With dependence, answers can reveal which side of the cut to inspect even if they never change the ranking. The first chance to use feedback then reduces the worst loss from linear to sublinear.

\paragraph{Where to inspect.}
We show that a sequential optimum needs only the ranking. On every list its gain equals the number of pairs of errors close enough to the cut to correct. This identity lets us compare policies on the same labels. Under independence we find the best single batch and give a way to decide which inspections to reserve for a second batch.

On recorded annotations we ask how much of the advantage of waiting survives a change in probability scale. Recalibration can move the best single batch while leaving every sequential decision intact.

\section{A sequential optimum from ranks alone}\label{sec:pivot}
Consider $n$ ranked items with binary labels $Y_1,\ldots,Y_n$. A policy inspects at most $b\le n$ distinct items, revealing their labels exactly. It then returns a set $S$ of $k$ distinct items from the entire list, including any unread items it chooses. Its reward is $H=\sum_{i\in S}Y_i$. We take $0<k<n$ unless otherwise stated. A policy may randomize, know the joint law and use all past answers. Requests in a batch precede all its answers. Each batch counts as one round.

\paragraph{When is the ranking trustworthy?}
Write $p_i=\Pr(Y_i=1)$. Independent labels with $p_1\ge\cdots\ge p_n$ retain that order among unread items after any observations. We need only this last property. Formally, for every $i<j$ and configuration $z$ of the other labels, assume
\begin{equation}\label{eq:ord}
 \Pr(1,0,z)\ \ge\ \Pr(0,1,z),
\end{equation}
with coordinates $i,j$ shown first. Summing over unspecified entries gives the posterior mean order after any history of positive probability. Revealing all but the pair gives the converse. In the convention of \citet[Theorem~3.6]{cai}, $(Y_n,\ldots,Y_1)$ is stochastically arrangement increasing. This condition allows mixtures sharing the same order. Reweighting by a nonnegative function of the total $N=\sum_iY_i$ preserves it whenever normalizable. In particular the total can be fixed. An answer may then change the odds for every remaining item. What matters is that no two unread items switch order.

\paragraph{Pivot.}
With $s$ known positives, we still need $j=k-s$ items. Among the unread items, ranks $j$ and $j+1$ are the last in and the first out. Inspect either, remove it from the unread list and repeat until the budget runs out or the decision is settled (\cref{alg:pivot}). Always choosing $j$ inspects a contiguous interval starting at $k$. After a one, inspect the next rank to the left of the interval. After a zero, inspect the next rank to its right. This takes $O(b)$ time after sorting, plus writing the output.
\begin{algorithm}[t]
\caption{Inspect at the selection boundary (Pivot)}
\label{alg:pivot}
\begin{algorithmic}[1]
\STATE $U\gets$ ranked list, $P,N_0\gets$ empty lists
\FOR{$t=1,\ldots,b$}
\STATE $j\gets k-|P|$
\IF{$j\le 0$ or $j\ge |U|$}
\STATE \textbf{break}
\ENDIF
\STATE Remove item $i$ at rank $j$ or $j+1$ from $U$.
\STATE Inspect $i$. Append it to $P$ if positive, else $N_0$.
\ENDFOR
\STATE \textbf{return} first $k$ items of $(P,U,N_0)$ in order
\end{algorithmic}
\end{algorithm}

\begin{theorem}[Simultaneous optimality]\label{th:pivot}
Under \eqref{eq:ord}, for every predetermined budget and every choice of boundary sides based on past observations, Pivot maximizes $\E u(H,N)$ for every function nondecreasing in its first argument. In particular it maximizes each tail probability of final hits, also conditional on any attainable total $N$.
\end{theorem}
\begin{proof}
At termination, include known positives first and known negatives last by pathwise improvement. An exchange toward an earlier unread item is favorable by pairing configurations in \eqref{eq:ord}. Their totals agree, and on the discordant pair the improvement from one additional hit is nonnegative. This argument applies after any history of positive probability.

Induct on remaining budget, allowing an arbitrary offset from known hits. Let $H_0$ be the current final count if we stop. For one probe of rank $i\le j$, the increment is
\[
 [u(H_0+1,N)-u(H_0,N)]\one\{Y_i=0,Y_{j+1}=1\}
\]
where labels are locally indexed and the bracket is evaluated only on the event. Swapping $i$ and $j$ preserves $H_0,N$, so \eqref{eq:ord} favors probing $j$. On the right the event is $Y_j=0,Y_i=1$ and $j+1$ is best. Both boundary probes have the same event.

With at least two probes, start with any optimal first choice $i\le j$. The old $j+1$ then has rank $j$, a boundary for either answer, since the residual quota becomes $j$ or $j-1$. A terminal child can also inspect it by indifference. By induction take this same second probe for both answers. The two probes commute, leaving the same conditional problem. Thus $j+1$ is optimal first. Starting anywhere on the right similarly makes $j$ optimal first. Applying this argument once more gives both choices. The induction allows stopping early as one can always ignore information.
\end{proof}

\paragraph{Why marginal order alone fails.}
Let $Z,A,B$ be independent fair bits. Take $Y=(Z,Z,A,B,1-Z,1-Z)$ with $k=3,b=1$. Every marginal is $1/2$. Either boundary probe gives at most $1.75$ expected hits even with optimal reordering. Probing the first item reveals the two certain hits in the outer pairs, giving $2.5$ in expectation. Mixing this law with a sufficiently small weight on a strictly ordered product law makes the marginal order strict while preserving the failure by continuity.

\subsection{Which errors does feedback correct?}
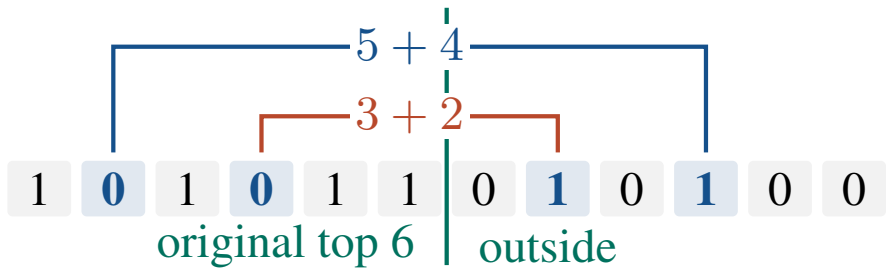
\begin{figure}[t]
\centering
\begin{tikzpicture}[x=.49cm,y=.46cm,font=\small]
\fill[black!5,rounded corners=1pt] (-0.43,-.4) rectangle (0.43,.4);
\node at (0,0) {1};
\fill[deepblue!13,rounded corners=1pt] (0.57,-.4) rectangle (1.43,.4);
\node[text=deepblue,font=\bfseries\small] at (1,0) {0};
\fill[black!5,rounded corners=1pt] (1.57,-.4) rectangle (2.43,.4);
\node at (2,0) {1};
\fill[deepblue!13,rounded corners=1pt] (2.57,-.4) rectangle (3.43,.4);
\node[text=deepblue,font=\bfseries\small] at (3,0) {0};
\fill[black!5,rounded corners=1pt] (3.57,-.4) rectangle (4.43,.4);
\node at (4,0) {1};
\fill[black!5,rounded corners=1pt] (4.57,-.4) rectangle (5.43,.4);
\node at (5,0) {1};
\fill[black!5,rounded corners=1pt] (5.57,-.4) rectangle (6.43,.4);
\node at (6,0) {0};
\fill[deepblue!13,rounded corners=1pt] (6.57,-.4) rectangle (7.43,.4);
\node[text=deepblue,font=\bfseries\small] at (7,0) {1};
\fill[black!5,rounded corners=1pt] (7.57,-.4) rectangle (8.43,.4);
\node at (8,0) {0};
\fill[deepblue!13,rounded corners=1pt] (8.57,-.4) rectangle (9.43,.4);
\node[text=deepblue,font=\bfseries\small] at (9,0) {1};
\fill[black!5,rounded corners=1pt] (9.57,-.4) rectangle (10.43,.4);
\node at (10,0) {0};
\fill[black!5,rounded corners=1pt] (10.57,-.4) rectangle (11.43,.4);
\node at (11,0) {0};
\draw[teal,thick] (5.5,-1.1)--(5.5,2.6);
\draw[brick,thick] (3,.52) -- (3,1.04)--(7,1.04)--(7,.52);
\node[fill=white,inner sep=1pt,text=brick] at (5.0,1.04) {\(3+2\)};
\draw[deepblue,thick] (1,.52) -- (1,2.04)--(9,2.04)--(9,.52);
\node[fill=white,inner sep=1pt,text=deepblue] at (5.0,2.04) {\(5+4\)};
\node[text=teal,anchor=east] at (5.32,-.82) {original top 6};
\node[text=teal,anchor=west] at (5.68,-.82) {outside};
\end{tikzpicture}
\caption{Pairs of errors on one realized list. The nearest left zero and right one have distances $\zzfirstleft$ and $\zzfirstright$. The first gain arrives at $b=\zzfirsthit$, the second at $b=\zzsecondhit$. Pivot needs only the inspected labels.}
\label{fig:clock}
\end{figure}

An extra hit replaces a zero inside the cut with a one outside. Pair these errors from the cut outwards. Let $i_r$ locate the $r$th zero going left from $k$, and $j_r$ the $r$th one going right from $k+1$. Distances start at one on each side, with missing positions at infinity. One inspection can be saved because an item can cross the cut unread. In \cref{fig:clock}, probing left at each step checks ranks \zztrace. Rank \zzenters{} then enters unread.
\begin{theorem}[Pathwise identity]\label{th:clock}
For every binary list, regardless of its law or the boundary choices, Pivot's gain over the original prefix after budget $b$ is
\begin{equation}\label{eq:clock}
 G_b=\#\{r\ge1:i_r+j_r\le b+1\}.
\end{equation}
\end{theorem}
\begin{proof}
Induct on $b$, the result being immediate at zero. Inspect the left boundary. A one removes a left position and a slot. All finite $i_r$ fall by one. A zero brings the first right item into the left prefix. If that item is zero, the left zero distances are unchanged and right one distances fall by one. If it is one, the first pair scores a hit immediately. The new distances are $i_{r+1}$ and $j_{r+1}-1$. In all cases decrementing the budget gives \eqref{eq:clock}. A right probe follows by reversing and complementing, which exchanges the two distance sequences and preserves gains. A terminal state has no possible further gain.
\end{proof}

Both boundary choices give the same hits on every list even when they return different sets. Only the distributional optimality claim needs \eqref{eq:ord}. Corrupting $t$ answers changes Pivot's true hits by at most $t$ (\cref{th:noise}).

\section{When can batching be exact?}\label{sec:rounds}
The proof of \cref{th:pivot} suggests sending two requests together. After probing the left boundary, the old right boundary is an optimal next probe for either answer. With $k=b\ge3$ and $n\ge2b$, a third request can cost expected hits. With fewer places to fill or fewer items left unread, larger batches can be safe.

\begin{theorem}[Exact round count]\label{th:rounds}
Let $1\le b<n$, $0<k<n$ and define
\[
 L=\min(k,n-b),\qquad U=\max(k+1,b+1).
\]
Put $d=\min(k,n-k,b,n-b)$. Under \eqref{eq:ord}, inspecting any subset of $[L,U]$ of size at most $b$ in the first batch and then running Pivot preserves \cref{th:pivot}. At most $\lceil d/2\rceil$ batches suffice for optimality. For independent labels with $1>p_1>\cdots>p_n>0$, every first batch maximizing expected hits with optimal continuation lies in this interval, and $\lceil d/2\rceil$ batches are necessary in the worst case over responses.
\end{theorem}

The interval has $b-d+2$ items. Inspect as many as fit, then request boundary pairs and a final singleton if needed. For the converse, some answers leave at least $d-2$ inspections and at least $d-2$ unread items on each side of the new cut. Strict independent means give these answers positive probability. Induction forces the remaining rounds (\cref{app:batch}). If $b=n$, one batch suffices. Zero budget and trivial quotas need no inspections.

The round requirement persists for arbitrarily close but strictly ordered probabilities. This makes exact equality a demanding criterion. We turn to the size of the loss.

\section{The price of batching}\label{sec:price}
Fix a joint law, quota $k$ and budget $b\ge1$. Let $V_r$ be the best expected hit count using at most $r$ batches and $V_\infty$ the best with sequential inspection. Both policies know the law. The next batch size can depend on all earlier answers, but the budget must hold on every path. We measure the worst loss in hits over a class $\mathcal C$ of laws by
\[
 \Delta_{b,r}^{\mathcal C}
 =\sup_{n\ge b,\, k,\,P\in\mathcal C}(V_\infty-V_r).
\]
Write $\rm ind$ for independent Bernoulli labels with sorted means and $\rm ord$ for all laws satisfying \eqref{eq:ord}. For a single batch we omit $r$.

\begin{theorem}[Additive gaps]\label{th:prices}
For one prescribed quota, as $b\to\infty$,
\begin{align}
 \Delta_b^{\rm ind}&\sim \sqrt{b/(8\pi)},\label{eq:gind}\\
 \Delta_{b,2}^{\rm ind}&\sim \frac{(b\log b)^{1/4}}{2^{3/4}\sqrt{\pi}},\label{eq:exacttwo}\\
 \Delta_{b,r}^{\rm ind}&=\Theta_r\!\left(b^{2^{-r}}(\log b)^{1/2-2^{-r}}\right),\label{eq:gr}\\
 \Delta_b^{\rm ord}&=(\sqrt{3}/36)b+O(\sqrt b),\label{eq:gord}\\
 \Delta_{b,2}^{\rm ord}&=\Theta(b^{2/3}).\label{eq:gtwo}
\end{align}
Here \eqref{eq:gr} holds for any fixed integer $r\ge1$. The upper bound in \eqref{eq:gind} extends to a weighted average over cutoffs on one final ranking, with nonnegative weights summing to one.
\end{theorem}

The rates follow from deciding how many inspections to spend on each side of the cut. The sharp constants require finer comparisons. Full proofs appear in \cref{app:rounding,app:three-level,app:sai,app:two,app:indrounds,app:sharp-two}.

\subsection{How far must we look on each side?}
Let $A(x)$ count zeros in the nearest $x$ positions on the left and $B(y)$ count ones in the nearest $y$ on the right. Pad short sides with known ones on the left and zeros on the right. Inspecting $x$ and $b-x$ positions next to the cut corrects at least $\min\{A(x),B(b-x)\}$ pairs. By \eqref{eq:clock},
\begin{equation}\label{eq:split}
 \max_{0\le x\le b}\min\{A(x),B(b-x)\}=G_{b-1}.
\end{equation}
The best split in hindsight thus gives up at most one hit to Pivot. It lies where the increasing and decreasing counts meet, up to integer rounding.

\paragraph{Independent labels.}
Keep an interval of plausible splits and inspect what they all require. The expected error count $W$ in the two still optional portions is initially at most $2b$. By independence, $W$ bounds the variance of $A(x)-B(b-x)$ throughout this interval.

By Bernstein's inequality all these differences lie within $O(\sqrt{W\log b}+\log b)$ of their means with high probability. Discarding splits far from the predicted crossing thus preserves a maximizer except on a rare event. It reduces $W$ to the same order since $W$ is the range of these means. In the final round, using the mean counts costs $O(\sqrt W)$ expected hits by a maximal inequality. Iterating gives \eqref{eq:gr}.

The logarithm is necessary. Let $k=b$ with $b$ items of mean $3/4$ and $b$ of mean $1/4$. Each inspection finds an error with probability $1/4$. Given $F,J$ inspected errors on the two sides, the conditional expected gain is $(F+J)/2-|F-J|/4$. Sequential choices keep the imbalance within one. With too few inspections left after the first batch, moderate deviations leave an irreparable imbalance. A large reserve faces the same tradeoff recursively, forcing the rate for each fixed $r$.

\paragraph{Order-preserving dependence.}
The same split argument gives a two-batch rule that needs no probabilities. Sample $t$ times with replacement from the nearest $2b$ positions, inspecting distinct items once. Use the sample to estimate both count curves, then inspect the prefixes for the best estimated split of the remaining $b-t$ inspections. The expected maximum estimation error is $O(b/\sqrt t)$. Balancing it with the $t$ spent gives $t=\lceil b^{2/3}\rceil$. The expectation here is over the sampling alone. On \emph{every} list this rule comes within $O(b^{2/3})$ expected hits of Pivot.

For necessity, mix three independent laws sharing the order. Two differ by $\Theta(b^{-1/3})$ in success probability far to the right. Their best splits differ by $\Theta(b^{2/3})$. Distinguishing them requires order $b^{2/3}$ early inspections there. In the third law those items are certain zeros, so the same inspections are wasted. Even knowing the mixture leaves this tradeoff.

\subsection{Why the one-batch constants differ}

\paragraph{Independence limits the cost to a fluctuation.}
With optimal output, expected hits given any transcript equal the sum of the $k$ largest posterior means. To compute the sum, count means at least $t$ for each $t\in(0,1)$, cap each count at $k$ and integrate. If $x_i$ is the probability that a sequential policy inspects $i$, this event is independent of $Y_i$. The expected count before capping is
\[
 z_x(t)=\sum_i[x_i p_i+(1-x_i)\one\{p_i\ge t\}].
\]
Concavity bounds the sequential value by integrating $\min(k,z_x(t))$. A random batch with the same inspection probabilities has the same mean count at each threshold. Only fluctuations across the cap can cost hits. For a count $Z$ with mean at most $k$, the loss relative to this upper bound is $\E(Z-k)_+$. For a mean above $k$, it is $\E(k-Z)_+$.

To construct the batch, pad to $b$ inspections, add a common uniform offset in $[0,1)$ to the cumulative sums of $x_i$ and round down. Inspect where this integer increases. This random batch preserves every $x_i$. At each threshold, its count has the law of an integer plus a sum of $m=b+1$ independent Bernoulli variables. The crucial point is that this holds \emph{after} averaging over batches. As the offset varies, the sorted inspected probabilities interlace. The unread count varies by at most one in the opposite direction, adding a final parameter of zero or one. Interlacing preserves real roots when averaging the associated polynomials (\cref{app:rounding}).

Equalizing the Bernoulli probabilities increases the loss from capping. After subtracting the integer shift, the worst cap is at an integer nearest $m/2$. Some deterministic batch does at least as well as the random one. Thus with $s=\lfloor m/2\rfloor$ and $p=s/m$,
\begin{equation}\label{eq:finite}
 \Delta_b^{\rm ind}\le mp(1-p)\Pr\{\operatorname{Bin}(m,p)=s\}.
\end{equation}
This gives $\sqrt{b/(8\pi)}+O(b^{-1/2})$.

For a matching example, put the cut halfway through a group of fair bits between nearly certain ones and nearly certain zeros. A fixed batch pays for fluctuations in the fair group or leaves some of it unresolved. Sequential inspection reads this group first, then spends the remaining budget on the side that reduces the imbalance. Suitable group sizes attain the upper bound to within $O((b\log b)^{1/4})$.

\paragraph{Dependence can hide which side matters.}
Take $n=2b$, $k=b$, $d=(3-\sqrt3)/6$ and $m=\lfloor bd\rfloor$. With equal probability use either $b-m$ certain ones followed by $b+m$ independent bits of mean $d$, or the reversed and complemented law. Pivot is optimal in each regime separately, so it matches or beats an informed purchase of $b$ uncertain items. A fixed batch reaches only $b/2+m$ uncertain items on average. Each adds at most $d(1-d)$ expected hits above the original prefix. The informed purchase attains this up to $O(\sqrt b)$ total error.

Conversely, inspect half the budget on each side of the cut. Under \eqref{eq:ord}, every prefix of an interval contains at least its proportional share of positives up to a random error. The expected maximum error over the relevant $O(b)$ positions is $O(\sqrt b)$ by comparison to sampling without replacement and a dyadic decomposition. Applying this three times at the last successful pair in \eqref{eq:clock} bounds the expected loss by
\[
 b\max_{0\le u\le1/2}u(1-u)(1/2-u)+O(\sqrt b).
\]
The maximizer is exactly $d$.

\section{Finding the best single batch}\label{sec:block}
The proof of \eqref{eq:finite} uses unknown inspection probabilities of an optimal sequential policy. We can find the best single batch directly from the label probabilities.

\begin{theorem}[Block]\label{th:block}
For independent labels with $p_1\ge\cdots\ge p_n$, some optimal single batch consists of $b$ consecutive ranks. Expected hits are unimodal in the starting rank of this block. The same holds for a weighted sum of hits at several cutoffs on one final ranking if the weights are log-concave with interval support.
\end{theorem}

Call the resulting optimizer Block. To prove contiguity, take an optimal purchase of minimum span. If it skips an interior rank, try exchanging that rank with either endpoint. This changes both the number of positives we expect to find and the scores left to fill the remaining slots. The changes can have opposite signs. Log-concavity orders the ratios of marginal losses across positive counts, making a positive weighted sum of the two exchange gains nonnegative. Some exchange thus shortens the span at no cost (\cref{app:block}).

\paragraph{Comparing neighbors.}
Write $B_j$ for the $b$ consecutive ranks after $j$. The blocks $B_j$ and $B_{j+1}$ differ only at ranks $j+1$ and $j+b+1$. Suppose we knew the number $S_j$ of positives among their $b-1$ shared labels. The two endpoints would then be adjacent in the unread list, with $k-S_j$ places still to fill. Their position relative to the cut is given by
\[
 M_j=j+1-(k-S_j).
\]
If $M_j>0$, both lie outside the cut. Inspect the higher probability item to find a positive. If $M_j<0$, both lie inside. Inspect the lower probability item to find a negative. At zero they straddle the cut and either is optimal.

The conditional advantage of $B_j$ factors into the endpoint difference $p_{j+1}-p_{j+b+1}$ and a coefficient of the same weak sign as $M_j$. A coupling of consecutive comparisons makes the expected coefficient nondecreasing in $j$. Its sign change locates a best block even with ties. For one cutoff, binary search with direct convolution takes $O(n+b^2\log(k+1))$ operations after sorting.

\section{What to reserve for a second batch}\label{sec:finite}
If $M_j$ could have either sign, we may want to inspect the shared items before choosing between the two endpoints. We apply this idea to a whole interval of possible blocks. Keeping starts $l,\ldots,h$ means inspecting their intersection first and reserving $h-l$ labels for the second batch.

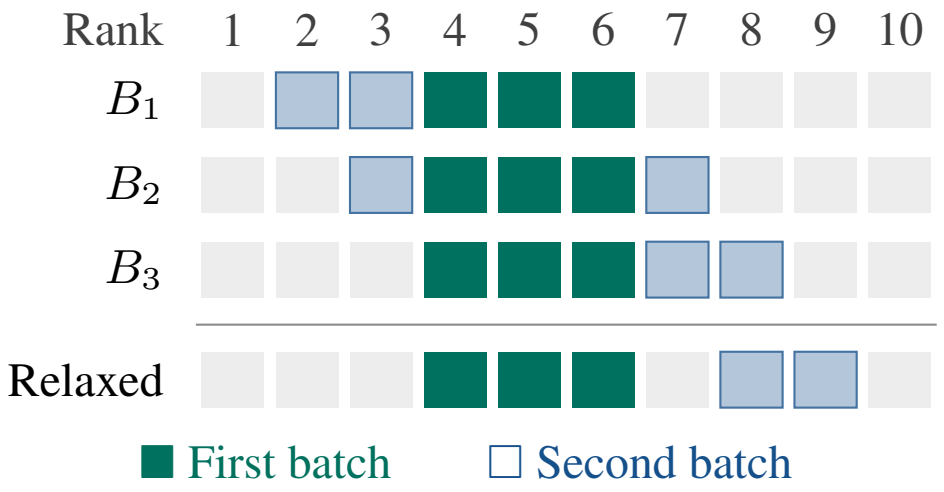
\begin{figure}[t]
\centering
\begin{tikzpicture}[x=.49cm,y=.56cm,font=\footnotesize]
\node[black!75] at (1,.84) {1};
\node[black!75] at (2,.84) {2};
\node[black!75] at (3,.84) {3};
\node[black!75] at (4,.84) {4};
\node[black!75] at (5,.84) {5};
\node[black!75] at (6,.84) {6};
\node[black!75] at (7,.84) {7};
\node[black!75] at (8,.84) {8};
\node[black!75] at (9,.84) {9};
\node[black!75] at (10,.84) {10};
\node[anchor=east,black!75] at (.32,.84) {Rank};
\node[anchor=east] at (.32,0) {$B_1$};
\fill[black!7] (0.58,-0.33) rectangle (1.42,0.33);
\fill[deepblue!32,draw=deepblue!80,line width=.4pt] (1.58,-0.33) rectangle (2.42,0.33);
\fill[deepblue!32,draw=deepblue!80,line width=.4pt] (2.58,-0.33) rectangle (3.42,0.33);
\fill[teal] (3.58,-0.33) rectangle (4.42,0.33);
\fill[teal] (4.58,-0.33) rectangle (5.42,0.33);
\fill[teal] (5.58,-0.33) rectangle (6.42,0.33);
\fill[black!7] (6.58,-0.33) rectangle (7.42,0.33);
\fill[black!7] (7.58,-0.33) rectangle (8.42,0.33);
\fill[black!7] (8.58,-0.33) rectangle (9.42,0.33);
\fill[black!7] (9.58,-0.33) rectangle (10.42,0.33);
\node[anchor=east] at (.32,-1) {$B_2$};
\fill[black!7] (0.58,-1.33) rectangle (1.42,-0.67);
\fill[black!7] (1.58,-1.33) rectangle (2.42,-0.67);
\fill[deepblue!32,draw=deepblue!80,line width=.4pt] (2.58,-1.33) rectangle (3.42,-0.67);
\fill[teal] (3.58,-1.33) rectangle (4.42,-0.67);
\fill[teal] (4.58,-1.33) rectangle (5.42,-0.67);
\fill[teal] (5.58,-1.33) rectangle (6.42,-0.67);
\fill[deepblue!32,draw=deepblue!80,line width=.4pt] (6.58,-1.33) rectangle (7.42,-0.67);
\fill[black!7] (7.58,-1.33) rectangle (8.42,-0.67);
\fill[black!7] (8.58,-1.33) rectangle (9.42,-0.67);
\fill[black!7] (9.58,-1.33) rectangle (10.42,-0.67);
\node[anchor=east] at (.32,-2) {$B_3$};
\fill[black!7] (0.58,-2.33) rectangle (1.42,-1.67);
\fill[black!7] (1.58,-2.33) rectangle (2.42,-1.67);
\fill[black!7] (2.58,-2.33) rectangle (3.42,-1.67);
\fill[teal] (3.58,-2.33) rectangle (4.42,-1.67);
\fill[teal] (4.58,-2.33) rectangle (5.42,-1.67);
\fill[teal] (5.58,-2.33) rectangle (6.42,-1.67);
\fill[deepblue!32,draw=deepblue!80,line width=.4pt] (6.58,-2.33) rectangle (7.42,-1.67);
\fill[deepblue!32,draw=deepblue!80,line width=.4pt] (7.58,-2.33) rectangle (8.42,-1.67);
\fill[black!7] (8.58,-2.33) rectangle (9.42,-1.67);
\fill[black!7] (9.58,-2.33) rectangle (10.42,-1.67);
\node[anchor=east] at (.32,-3.3) {Relaxed};
\fill[black!7] (0.58,-3.63) rectangle (1.42,-2.97);
\fill[black!7] (1.58,-3.63) rectangle (2.42,-2.97);
\fill[black!7] (2.58,-3.63) rectangle (3.42,-2.97);
\fill[teal] (3.58,-3.63) rectangle (4.42,-2.97);
\fill[teal] (4.58,-3.63) rectangle (5.42,-2.97);
\fill[teal] (5.58,-3.63) rectangle (6.42,-2.97);
\fill[black!7] (6.58,-3.63) rectangle (7.42,-2.97);
\fill[deepblue!32,draw=deepblue!80,line width=.4pt] (7.58,-3.63) rectangle (8.42,-2.97);
\fill[deepblue!32,draw=deepblue!80,line width=.4pt] (8.58,-3.63) rectangle (9.42,-2.97);
\fill[black!7] (9.58,-3.63) rectangle (10.42,-2.97);
\draw[black!45] (.5,-2.65)--(10.5,-2.65);
\end{tikzpicture}

{\footnotesize\textcolor{teal}{$\blacksquare$ First batch}\qquad\textcolor{deepblue}{$\square$ Second batch}}
\caption{Three possible blocks for $b=k=5$ and $p_i=(11-i)/11$. The first batch inspects ranks \zzfirstset. After three negatives, the best completion of a row buys \zznestedset. If we optimize over the unread list instead, we buy \zzrelaxedset{} and can still return rank 7. This strictly improves expected hits (\cref{app:hole}).}
\label{fig:common}
\end{figure}

\paragraph{Which starts should remain available?}
The comparisons $M_j$ are nondecreasing since shifting the shared portion one place can lose at most one positive. Discard the left block of each pair with $\E M_j<-g$ and the right block of each pair with $\E M_j>g$. A larger radius $g$ keeps more options open.

\begin{theorem}[Two batches]\label{th:radius}
Assume independent labels with sorted means and $2\le b\le\min(k,n-k)$. For $k-b\le j<k-1$ set $M_j=j+1-k+\sum_{i=j+2}^{j+b}Y_i$ and let $D=\max_j(p_{j+1}-p_{j+b+1})$. For $g\ge0$ put
\[
\begin{aligned}
 l&=k-b+\#\{j:\E M_j<-g\},\\
 h&=k-1-\#\{j:\E M_j>g\}.
\end{aligned}
\]
Inspect $Q=\{h+1,\ldots,l+b\}$ first. Given its answers, complete the block $B_u=\{u+1,\ldots,u+b\}$ with highest conditional expected hits among $l\le u\le h$.

Let $Z_j$ be the expected hit advantage of $B_j$ over $B_{j+1}$ given their $b-1$ common answers. Write $Z_j^\pm=\max\{\pm Z_j,0\}$. The expected shortfall relative to Pivot is exactly
\begin{align*}
R(l,h)={}&\sum_{j<l}\E Z_j^+ +\sum_{j\ge h}\E Z_j^-\\
&+\sum_{l\le j<h}\E\min_{\sigma\in\{+,-\}}\E[Z_j^\sigma\mid Y_Q].
\end{align*}
If the second batch may instead inspect any $h-l$ consecutive unread items, its optimal loss is at most $R(l,h)$. Moreover,
\[
 R(l,h)\le D\left(2\int_g^\infty e^{-2x^2/(b-1)}\,dx+\sqrt{2g}\right).
\]
\end{theorem}

Each term prices a choice between two adjacent blocks. Outside the retained interval we are committed to one side. Inside, we use the first answers to choose the side with smaller expected loss. The conditional comparisons change sign at most once, so one block realizes all these choices (\cref{app:finite}). Padding with known ones and zeros covers budgets near the ends of the list.

With the restriction lifted, Block runs on the unread list. The two batches can then leave a gap in the original ranking, which can strictly reduce the loss (\cref{fig:common}).
\subsection{Why two batches cost a fourth root}
There are two risks in \cref{th:radius}. A narrow range discards options that matter on rare answers. Hoeffding's inequality gives the tail integral for these mistakes. A wide range postpones many uncertain inspections. The conditional variance of each retained comparison is at most $2g$, giving the square root term.

Set $g_*=\sqrt{(b-1)\log b/8}$. The tail integral is then of smaller order than $(b\log b)^{1/4}$. To obtain the sharp constant in \eqref{eq:exacttwo}, we bound the remaining loss by integrating a one-sided normal tail. The weights of errors in the two directions sum to at most one after integration over starts. Bounding the tails separately would lose this saving (\cref{app:sharp-two}).

The matching example has a large central group of fair bits and two groups on each side. The inner groups have a small probability of contradicting the original cut and the outer groups a smaller one. A large central imbalance makes it useful to skip inner items on the surplus side and inspect more on the other. Such imbalances are rare but costly enough to force any competitive first batch to preserve this option on \emph{both} sides. On typical answers this leaves enough variance in the second batch to match the upper bound. The argument permits arbitrary purchases in both rounds.

\paragraph{Choosing a radius in practice.}
Grid compares a best single block with several radii before seeing any answers. It scores each by its independent expected hits using the optimal second block on the unread list. The grid includes $\sqrt{2}\,g_*$ and multiples of a local standard deviation. Adding $g_*$ itself guarantees the sharp leading upper bound because the enlarged search can always select it. We report this variant separately (\cref{app:num}).

\paragraph{Check against unrestricted optima.}
On \zzstress{} heterogeneous independent lists with $b=5$ through $9$, Grid matches the best two-batch value on \zzgridequal{} lists. Its mean shortfall is \zzgridmean{} hits. Trying every interval $[l,h]$ with an optimal second block matches throughout. Whether this always suffices is open. In the two-group example of \cref{app:indrounds}, Grid comes within \zzmaxbench{} hits of optimal across \zzbenches{} budgets.

\section{What does feedback add on recorded lists?}\label{sec:replay}
The independent optimum for one batch depends on the probabilities. The sequential rule needs only their order. This gives a way to test an explanation for a large observed gap. Can a better choice of \emph{where} to inspect remove the apparent benefit of waiting?

\paragraph{One ranking per target.}
We replay decisions on \zzn{} binary targets from GoEmotions \citep{go}, HateXplain \citep{hate}, EmpatheticDialogues \citep{ed} and MELD \citep{meld}. We use majority judgments in the first two collections, recorded situation categories in the third and utterance emotions in the fourth. A request reveals the recorded answer for one target and item. Each policy sees only its own answers. We return known positives, then fill from unread items in rank order. The evaluator counts positives in the final set. We give each target equal weight. Targets and quotas share records.

For each target we reserve about a quarter of the training texts for calibration. We fit a logistic combination of two text models on the rest and rank the evaluation records once. We preserve this order, including ties, throughout \cref{sec:replay}. We set $k=b=\lceil .05n\rceil$ and repeat with $k=b=\lceil .01n\rceil$. These lists have been used in earlier comparisons. The analysis is exploratory.

\paragraph{One measure of feedback.}
We report mean hits for Pivot minus mean hits for a given policy. For a \emph{model} gap, we compute both expectations under independent Bernoulli labels at the supplied probabilities. For a \emph{replay} gap, we run both policies on the recorded answers. The replay compares decisions on fixed lists. It cannot establish independence or the posterior order in \eqref{eq:ord}.
\subsection{Changing the probability scale}\label{sec:cal}
A monotone calibration map can move Block to a different part of the list. It leaves every inspection and selection by Pivot unchanged. Consider \emph{admiration} in GoEmotions at the 5\% quota. Raw scores predict an advantage for Pivot of just \zzheldforecast{} hits. In replay, Pivot returns \zzheldpivot{} hits and Block returns \zzheldraw{}. After beta calibration Block also returns \zzheldpivot{}, without waiting for intermediate answers.
\begin{figure}[t]
\centering
\begin{tikzpicture}[x=2.24cm,y=.44cm,font=\footnotesize]
\foreach \x in {0,0.5,1,1.5,2}{
\draw[black!14] (\x,-.52)--(\x,5.52);
\node at (\x,-1) {\x};}
\newcommand{\calrow}[4]{
\node[anchor=east] at (-.06,#1) {#2};
\draw[black!40,thick] (#3,#1+.14)--(#4,#1-.14);
\fill[deepblue] (#3,#1+.14) circle[radius=2.2pt];
\draw[brick,thick,fill=white] (#4,#1-.14) ++(-1.9pt,-1.9pt) rectangle ++(3.8pt,3.8pt);}
\input{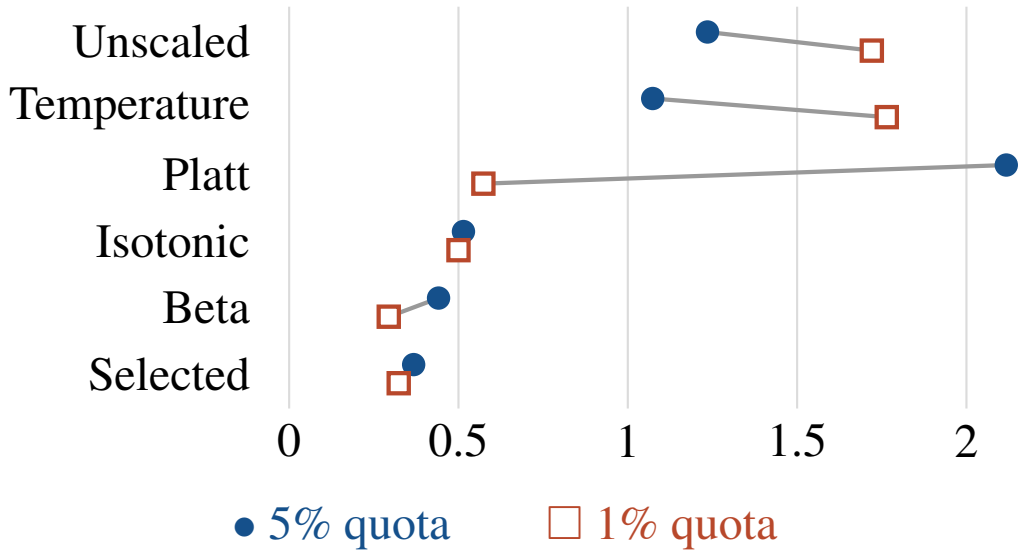}
\end{tikzpicture}

{\footnotesize\textcolor{deepblue}{$\bullet$ 5\% quota}\qquad\textcolor{brick}{$\square$ 1\% quota}}
\caption{Replay gap in mean hits, Pivot minus Block. Each row changes the probability scale while keeping the same ranks. Selected chooses a map per target by log loss on the reserved training texts.}
\label{fig:scale}
\end{figure}

\paragraph{How to choose the map.}
Our planned calibration method, Platt scaling, reduces the mean absolute error in predicting Block hits at 5\% from \zzrawmae{} to \zzplattmae{}. Yet it \emph{widens} the replay gap at this quota (\cref{fig:scale}). Better forecasts can accompany worse choices.

We added the last row of \cref{fig:scale} after comparing the individual maps. For each target we choose the map with lowest five-fold log loss on the calibration sample, including the raw scores as a candidate. We refit it there and apply it at both quotas. No evaluation label enters this fit or per-target choice.

With this rule, the mean gap to Pivot falls from \zzoriginalfive{} to \zzlossfive{} hits at 5\% and from \zzoriginalone{} to \zzlossone{} at 1\%. At 5\%, GoEmotions accounts for \zzgogainfive{} of the \zzjointnetfive{} net additional hits. At 1\%, GoEmotions and EmpatheticDialogues contribute almost equally (\cref{tab:corpora}).

\begin{table}[t]
\centering\small
\caption{Mean hits for Pivot minus each policy. Each target keeps the ranking and map from the Selected row of \cref{fig:scale}. Model uses independent labels. Replay uses the recorded lists. Center and Block use one batch, Half and Grid two. All four inspect $b=k$ labels.}
\label{tab:key}
\begin{tabular*}{\columnwidth}{@{\extracolsep{\fill}}lrrrr@{}}
\toprule
&\multicolumn{2}{c}{5\% quota}&\multicolumn{2}{c}{1\% quota}\\
\cmidrule(lr){2-3}\cmidrule(lr){4-5}
Policy & Model & Replay & Model & Replay\\\midrule
\rowsinput figs/key.tex
\bottomrule
\end{tabular*}
\end{table}

\subsection{Acting on intermediate answers}
We now keep this map fixed. Center inspects a single block centered on the cut. Half runs Block with half the budget, removes the inspected items, then runs Block again for the remaining slots and budget. Grid plans both rounds as in \cref{sec:finite}. Its second block can leave a gap in the original order.

Most of the observed gain comes from inspecting at all. At 5\%, a single Block adds \zzblockgainfive{} hits over keeping the uninspected prefix. Pivot adds another \zzlossfive{} (\cref{tab:key}). Of the two-batch rules, the model favors Grid over Half at both quotas. The replay favors Grid at 5\% and Half at 1\%. At the smaller quota, the model favors Grid on \zzpredwinsone{} targets. In replay, Grid beats Half on \zzgridwinsone{}, ties on \zzgridtiesone{} and loses on \zzgridlossone{}. The reversal spans all three collections with multiple targets.

\paragraph{Can we tell when to wait?}
Suppose the total delay of using Pivot instead of Block costs one hit per target. At 5\%, the model predicts gains above one hit on \zzsuggestedfive{} targets, identifying \zzidentifiedfive{} of the \zzeligiblefive{} that exceed this threshold in replay. At 1\%, it recommends waiting on \zzsuggestedone{} targets and identifies none of the \zzeligibleone{} that exceed the threshold. This illustrative cost was chosen after the replay. The groups are small and each target gives just one realization (\cref{tab:signals}).

\paragraph{Earlier comparisons.}
Two planned tests with rankers fit on the full training split also fell short. At 5\%, Pivot met the one-hit threshold but fell short of 5\% of Block's gain over the uninspected prefix. In a separate uncalibrated reconstruction, Grid recovered less than half the gap from Block to Pivot at either quota. We report each comparison with its own baseline in \cref{app:original,app:rebuilt}.

\section{Related work}
The mixed-knapsack results of \citet{probe} and \citet[Sec.~2]{schedule} give approximation guarantees for more general profits. The latter also use marginal probing probabilities and bound the adaptivity ratio. We use binary outcomes to control absolute losses through a distributional rounding argument. For one slot, \citet[Lemma~3]{xu} already show that any $b$ of the first $b+1$ items suffice under independence. More general resource allocation with probing appears in \citet{xunew}. In multi-selection Pandora's problem with optional inspection \citep{pandora}, costs enter the utility directly. A hard cap here applies even on unlikely paths.

Optimal Boolean testing minimizes expected time to certainty \citep{halpern}. A selection can be settled earlier, for example once every unread item can be included. Optimal expected testing time alone does not imply optimal hit distributions on truncation. The dependence condition is classical \citep{cai}. Our results concern its consequences for selection. Limited rounds have also been studied for stochastic cover \citep{ghuge}. Active search rewards discoveries among inspected items \citep{jiang}, and ProbeTop-$k$ requires interviewing before selection \citep{epstein}. With independent binary labels and that eligibility restriction the highest probabilities suffice. Here judgments about items that never enter the collection also have value.

In batched bandits \citep{gao2019batched}, the same arm can be pulled repeatedly to learn its mean, rewards accrue throughout, and lower bounds can allow adaptive batch sizes. Here each item has a single latent bit, and only the final set earns reward. Even disclosing the entire joint law to the learner leaves a price for delayed observations. Our lower bounds also allow the next batch size to depend on all earlier outcomes.

\section{Implications and limits}
A policy may need many rounds to match sequential inspection exactly even when it loses little by using just one batch. Under independence, comparing Pivot to the optimal fixed batch isolates the cost of delayed feedback. On recorded lists, the same comparison also reflects the probability estimates used to place that batch.

\paragraph{What can be learned after one batch?}
The inspected labels alone bound how many more hits Pivot could have earned, with no probability assumptions. Hold the returned set fixed. Assign zero to its unread items and one to all other unread items. This maximizes the gain from switching to Pivot over every completion of the transcript (\cref{app:recalibration}). For the calibrated Block at 5\% in \cref{tab:key}, the bound is at most one hit on \zzbound{} targets. It is available only after inspection.

Correlated utterances may reverse the order of unread items. Recorded labels can be noisy and one annotation may cover several categories. We study a fixed binary question per request. Delay, reviewer effort and the cost of building the ranking are outside the comparison.

\paragraph{Reproducibility.}
In a writable copy of the anonymous supplement, run \texttt{bash check.sh complete}. It checks small optima and regenerates the figure and table inputs from the supplied results, including the target totals in \texttt{joint/joint.csv} for \cref{tab:key}. Rebuilding rankings and replaying individual purchases require authorized access to the collections and text models.

\section*{AI Disclosure Statement}
Generative AI tools were used to formulate the research problem, develop selection algorithms and mathematical proofs, conduct literature searches, implement and analyze replay experiments, and draft and revise the manuscript. Computational checks included comparisons with exact optima on small instances and recomputation of experimental summaries from recorded results.

\section*{Impact Statement}
Targeted review can concentrate exposure to distressing material. Curation requires data permissions, privacy protections and support for reviewers. Recorded emotions and majority labels may omit minority perspectives. They establish neither mental state nor fitness for a clinical use. Ordering by purchased answers can reveal sensitive information. Our guarantees address hit counts alone.

\clearpage
\appendix
\onecolumn
\section{The selection boundary}\label{app:bound}
\subsection{Robustness to ordering and annotation errors}
\begin{proposition}[Stability]\label{th:noise}
If at most $t$ queried answers are flipped, even adaptively, true final hits change by at most $t$ relative to truthful Pivot. For independent labels of arbitrary means $p$ in the supplied order, expected regret against an optimal adaptive strategy knowing $p$ is at most
\[
 \min_{1\ge q_1\ge\cdots\ge q_n\ge0}\sum_i |p_i-q_i|.
\]
\end{proposition}
\begin{proof}
Write $F(y)$ for truthful realized hits. Flipping a zero to one on the left adds one initial hit and deletes a zero distance. The new $r$th distance lies between the old $r$th and $(r+1)$st. Thus at most one gain is lost. On the right insertion can add at most one gain. Hence $F$ is coordinatewise nondecreasing with increments at most one. Complete the erroneous transcript to $y'$ by keeping all unread bits true. The same queries and output occur under truthful execution on $y'$ with the same coins. With $a$ false positives and $c$ false negatives, $F(y')-F(y)\in[-c,a]$. Rescoring the selected items on $y$ adds an amount in $[-a,c]$.

Under independence, $\E_p F$ inherits coordinate slopes in $[0,1]$. The oracle value has the same monotone Lipschitz property. At budget zero take the largest means. Inducting on budget, for a fixed first query all other coordinates enter through mixtures of continuation values. The slope in the queried mean is $1+V_{k-1}-V_k$ using optimal continuation values on the remaining items. It lies in $[0,1]$ by extending or truncating a final set by one. Trivial quotas are immediate. Maximizing over first queries preserves these bounds. Thus the difference changes by at most one times each coordinate change, and vanishes at any sorted $q$.
\end{proof}

\subsection{Proof of \cref{th:rounds}}\label{app:batch}
\begin{proof}
For a single probe the claim on first choices holds by the proof of \cref{th:pivot}. Strictness outside the two boundaries follows from the one-probe gains $(1-p_i)p_{k+1}$ on the left and $p_i(1-p_k)$ on the right.

Induct on $b$. For $i<k$, the best strategy forced to start with $i$ can next probe the old $k+1$, regardless of the answer. Interchange the probes. After $k+1$, the optimum can start with $i$ in both children when $i\ge L$, since $n-b$ is unchanged and the new quota is $k$ or $k-1$. Trivial children allow any probe. If $i<L$, a zero answer preserves $L$ and excludes $i$ by induction under strict probabilities. For $k=n-1$ this child is trivial, but the one child instead preserves $L=n-b$ since $b\ge2$. Strict loss on a positive-probability branch proves necessity. The right side follows by reversal and complementation for mean hits. For sufficiency the same argument applies to $u$ since, at fixed total, hits of the complementary selection on complemented labels differ by an additive constant.

After $t$ probes within the band with $s$ positives, all remaining band members have ranks in $[L,U-t]$, inside the new band
\[
 [\min(k-s,n-b),\max(k-s+1,b-t+1)].
\]
Thus any such subset works. Conversely each member of a first batch can be put first by permutation.

The band size is $m=b-d+2$. If $d\le2$, take all $b$ at once. Otherwise take $m$, then use pairs of boundaries and a final single probe if needed. For necessity let the first batch size be $1\le t\le m$ and set $e=d-2$. Choose $s\in[0,t]$ integral so that $k-s$ and $n-k-t+s$ are both at least $e$. This is possible since $k,n-k\ge e$ and $n-t\ge2e$. Every configuration occurs with positive probability. On this branch $b-t\ge e$ and $n-b\ge e$ too. Exact optimality requires conditional optimality, so induction forces at least $\lceil e/2\rceil$ more rounds.
\end{proof}
\paragraph{Exact batching preserves realized hits.}
Consider the deterministic schedule above with a fixed choice of initial subset and the terminal order of Pivot. For every binary vector this schedule and Pivot return the same number of hits. Indeed their expectations agree for every strictly decreasing vector of independent probabilities in $(0,1)^n$. Both procedures use just the order. Their difference in expectation is a multilinear polynomial vanishing on an open set, hence is identically zero. At binary vertices this is precisely equality on each individual vector. This extends the identity in \cref{fig:clock} to the entire schedule even when it reaches beyond the two adjacent ranks.

With $n=20,k=4,b=12$, inspect the ten positions in $[4,13]$ together and then the two current boundaries if needed. With the same budget but $n=24,k=12$, the initial band has just two ranks and six rounds can be necessary.

\section{Sharp cost of one batch under independence}
\subsection{An explicit bound by interlacing}\label{app:rounding}
Consider any adaptive policy under independent labels. Pad it to $b$ distinct inspections, which can only help since information may be ignored. Write $x_i$ for the probability of inspecting item $i$. The event of inspecting $i$ is independent of its label. Conditional on a complete transcript, the posterior means are the observed labels and the original unread probabilities. Thus the number of posterior means at least $t\in(0,1)$ has expectation
\[
 z_x(t)=\sum_i[x_i p_i+(1-x_i){\bf 1}\{p_i\ge t\}].
\]
For any mixture of depths with nonnegative weights summing to one, let $H(u)=\sum_k w_k\min(k,u)$. Integrating threshold counts and using concavity gives the adaptive upper bound $\int_0^1 H(z_x(t))\,dt$.

Put $u_i=\sum_{a\le i} x_a$, $u_0=0$. Draw one $U$ uniformly on $[0,1)$ before reading any labels. Inspect item $i$ if
\[
 \lfloor u_i+U\rfloor-\lfloor u_{i-1}+U\rfloor=1 .
\]
This buys exactly $b$ items with the same marginals, so the resulting threshold count $Z$ at any fixed $t$ has mean $z_x(t)$. We show that, up to a deterministic shift, $Z$ has the law of a sum of $b+1$ independent Bernoulli variables. This assertion is marginal at each threshold.

Let $F_U$ count unread items with $p_i\ge t$. Since such scores form a prefix of the original order, $F_U$ is nonincreasing in $U$ and takes at most two consecutive values. Write $c=\min_U F_U$. The $r$th inspected item has index $\min\{i:u_i+U\ge r\}$ and score $s_r(U)$. For $U>V$ the indices, hence the scores, interlace since $U-V<1$. In particular
\[
 s_r(U)\ge s_r(V),\quad s_r(V)\ge s_{r+1}(U)\quad(r<b).
\]
Append the additional Bernoulli parameter $F_U-c\in\{0,1\}$, sorting all $m=b+1$ parameters in decreasing order as $a_1(U),\ldots,a_m(U)$. The two extended lists still interlace. Equal added parameters go at the same end. In the other case $V$ receives a leading one and $U$ a trailing zero.

Consequently $\min_U a_j(U)\ge\max_U a_{j+1}(U)$ for each $j<m$. The polynomial
\[
 P(y)=\E_U\prod_{j=1}^m(y-a_j(U))
\]
has all its roots $\lambda_1,\ldots,\lambda_m$ in $[0,1]$. Indeed in the strict case each summand has the same alternating signs at $1$, one point in each intervening gap, and $0$. For ties or endpoints first replace $a_j(U)$ by $(1-\epsilon)a_j(U)+\epsilon(m+1-j)/(m+1)$ and pass to the limit by compactness. Given $U$, $Z-c$ is a sum of independent Bernoulli variables with the displayed parameters. Hence its unconditional generating polynomial is
\[
 \E z^{Z-c}=(1-z)^mP(1/(1-z))
 =\prod_{j=1}^m(1-\lambda_j+\lambda_j z),
\]
proving the assertion.

At any integer depth $k$, put $Y=Z-c$ and $r=k-c$. The Jensen loss equals
\[
 \min\{\E (Y-r)_+,\E (r-Y)_+\}.
\]
It vanishes outside $0<r<m$. Replacing two Bernoulli parameters by their average weakly increases both expectations. Conditional on the other trials, this replacement adds one fourth their squared difference times the second forward difference of the convex payoff. Repeatedly averaging the largest and smallest parameters makes them converge to the common mean $p$, since their sum of squares drops by half the squared range at each step. Thus we can upper bound the loss by replacing $Y$ with $\operatorname{Bin}(m,p)$. The first expectation then increases with $p$, the second decreases, and they coincide at $p=r/m$.

At this crossing, expanding the binomial sum gives the common value
\begin{align*}
 G_m(r)
 &= m p(1-p)\Pr\{\operatorname{Bin}(m-1,p)=r-1\}\\
 &=\frac{r(m-r)}m \binom{m}{r}
 (r/m)^r(1-r/m)^{m-r}.
\end{align*}
For $1\le r<m-1$, the ratio $G_m(r+1)/G_m(r)$ equals $h(r)/h(m-r-1)$ where $h(s)=(1+1/s)^{s+1}$ decreases on $(0,\infty)$. Hence $G_m$ is maximized at $\lfloor m/2\rfloor$. Averaging over depths and integrating preserves the bound, and the best deterministic batch performs at least as well as the random batch. For $b\ge1$, Stirling's formula gives
\[
 \Delta_b^{\rm ind}\le G_{b+1}(\lfloor(b+1)/2\rfloor)
 =\sqrt{b/(8\pi)}+O(b^{-1/2}).
\]

\subsection{A three-level example}\label{app:three-level}
For even $b$ sufficiently large let $q=(\log b/b)^{1/4}$, $R$ be the least even integer at least $bq$, and $M=b-R$. Take $b$ high, $M$ middle and $b$ low items with respective probabilities $1-q,1/2,q$. Use $k=b+M/2$.

For any policy making $b$ purchases, write $h,e,l$ for their counts from the three groups and $S$ for the number positive. Put $D=S-h-e/2$ and $u=(M-e)/2$. The posterior threshold counts on $(q,1/2)$ and $(1/2,1-q)$ are $k+D+u$ and $k+D-u$. Below $q$ the count is at least $k$, and above $1-q$ it is $S\le k$. Since an item's purchase event is independent of its label,
\[
 \E D=q\E(l-h),\qquad
 \E S=b/2+(1/2-q)\E(h-l).
\]
Integrating, the optimal expected hits given this acquisition policy are
\begin{align*}
 C-(1/2-q)\E \max\{|D|,u\},\\
 C=qk+qb/2+(1-2q)k.
\end{align*}
Indeed the two middle intervals each have length $1/2-q$ and their clipped counts sum to $2k+D-\max\{|D|,u\}$.

For a fixed batch, $D$ is the sum of $e$ independent centered fair bits and independent noise from the other groups. For any centered variable $W$ independent of $D$ and supported on $[-u,u]$,
\[
 \E(|D+W|\mid D)\le (|D-u|+|D+u|)/2
 =\max\{|D|,u\}
\]
by convexity. Take $W$ to be the sum of $M-e$ fresh independent centered fair bits. Then $D+W$ consists of $M$ centered fair bits plus the noise. Dropping this noise can only decrease the absolute first moment since zero minimizes the expected absolute deviation of a symmetric variable. Consequently
\[
 \E\max\{|D|,u\}\ge \E|\operatorname{Bin}(M,1/2)-M/2|
 =2G_M(M/2).
\]

An adaptive strategy first reads the entire middle group, giving $D_0=S_{\rm mid}-M/2$. At each remaining step read a high item if $D>0$, a low item otherwise, with $D$ updated after each response. Each step changes $D$ with conditional probability $q$, always moving it toward zero when nonzero. The number $L$ of changes is $\operatorname{Bin}(R,q)$ independent of $D_0$. At completion $u=0$ and $|D|\le 1+(|D_0|-L)_+$. With $\mu=Rq\ge\sqrt{b\log b}$, Chernoff's bound gives $\Pr(L<\mu/2)\le e^{-\mu/8}$, and Hoeffding's bound gives $\Pr(|D_0|>t)\le 2e^{-2t^2/M}$. Thus
\[
 \E (|D_0|-L)_+\le b e^{-\mu/8}
 +\int_{\mu/2}^{\infty}2e^{-2t^2/M}\,dt=O(1).
\]
The integral is at most $(M/\mu)e^{-\mu^2/(2M)}$. The resulting gap is at least
\begin{align*}
 (1-2q)G_M(M/2)-O(1)
 =\sqrt{b/(8\pi)}-O((b\log b)^{1/4}).
\end{align*}
For odd $b$ use the construction at $b-1$. The adaptive value cannot decrease. The best fixed value rises by at most one since removing one inspection changes only a single posterior coordinate by at most one under independence, and the sum of the largest $k$ coordinates is one-Lipschitz in that coordinate.

\section{Sharp cost of one batch with dependence}\label{app:sai}
\subsection{Sharp linear gap for one cutoff under order preservation}

Let $\Delta_b^{\rm ord}$ be the supremum of the difference between
optimal sequential and optimal fixed-batch expected hits over finite
$n\ge b$, a single cutoff $k$, and order-preserving binary laws.
Here order preservation means that, with the other labels fixed,
replacing $01$ by $10$ at any two indices in increasing order never
decreases the joint probability mass.

\begin{theorem}\label{thm:ord-linear}
As $b\to\infty$,
\[
  \Delta_b^{\rm ord}=\frac{\sqrt{3}}{36}\,b+O(\sqrt b).
\]
The lower bound uses an equal mixture of two ordered product laws.
For even $b$, inspecting the nearest $b/2$ items on each side of
the cutoff, omitting any missing items, achieves the upper bound
on the loss relative to the sequential optimum.
\end{theorem}

We first control deviations from concavity of the cumulative count.
Write $\bar Y_I$ for the mean of the labels in a nonempty interval $I$.
For intervals $I,J$ write $I<J$ when every index in $I$ precedes every
index in $J$.

\begin{lemma}\label{lem:ord-chord}
On a panel of length $L$ with an order-preserving binary law, let
\[
 E_L=\max_{I,J}\frac{|I||J|}{|I|+|J|}
                    (\bar Y_J-\bar Y_I)_+,
\]
where the maximum ranges over adjacent nonempty intervals $I<J$
and an empty maximum is zero. Then $\mathbb E E_L=O(\sqrt L)$
with an absolute constant.
\end{lemma}

\begin{proof}
First take any two disjoint intervals $I<J$, possibly separated by
a gap. Condition on the labels outside their union and on the total
number of ones in the union. Under the uniform distribution on the
remaining configurations, the number of ones in $I$ is hypergeometric.
The likelihood ratio of its actual conditional law relative to this
hypergeometric law is nondecreasing. Indeed the ratio at a count is
proportional to the average joint mass over configurations with that
count. From a uniform configuration at any feasible count below the
maximum, exchange a uniformly chosen zero in $I$ and a uniformly chosen
one in $J$. The result is uniform at the next count by symmetry, and
the joint mass cannot decrease. Thus the actual count in $I$
stochastically dominates the hypergeometric count, since a nondecreasing
likelihood ratio crosses one at most once from below.

Set $s=\min(|I|,|J|)$. When $\bar Y_J-\bar Y_I\ge t>0$, the shorter
interval's mean deviates from the pooled mean by at least $t/2$ in
a specified direction, down for $I$ or up for $J$. This event is
decreasing in the count in $I$ at fixed total. The preceding comparison
and the sampling-without-replacement bound \citep{hoeffding} give
\[
  \Pr(\bar Y_J-\bar Y_I\ge t)\le \exp(-s t^2/2).
\]
The bound is uniform in the conditioning.

Append zeros to obtain length $M$, the least power of two at least $L$.
This preserves the order condition. At level $h$ partition the panel
into $2^h$ dyadic intervals of length $s_h=M2^{-h}$.
Let $Z_h$ be the maximum of $(\bar Y_V-\bar Y_U)_+$ over ordered pairs
$U<V$ of dyadic intervals whose shorter length is $s_h$. Both intervals
come from levels $0,\ldots,h$, so there are fewer than $4^{h+1}$ pairs.
A union bound followed by integration gives
\[
 \Pr(Z_h\ge t)\le \min\{1,4^{h+1}\exp(-s_h t^2/2)\},
 \qquad \mathbb E Z_h=O\!\left(\sqrt{(h+1)/s_h}\right).
\]

Decompose each of $I,J$ into maximal dyadic subintervals. There are
at most two at each level on each side, since any cell strictly between the first and last cells contained at this level has its sibling inside the interval. Before taking the positive
part, the expression defining $E_L$ equals
\[
 \sum_{U\subseteq I,\,V\subseteq J}
 \frac{|U||V|}{|I|+|J|}(\bar Y_V-\bar Y_U),
\]
where the sum runs over the two decompositions. At most $8(h+1)$ terms
have shorter length $s_h$, and each coefficient is at most $s_h$.
Consequently
\[
 \mathbb E E_L
 \le \sum_{h=0}^{\log_2 M}8(h+1)s_h\,\mathbb E Z_h
 =O\!\left(\sqrt M\sum_{h\ge0}(h+1)^{3/2}2^{-h/2}\right)
 =O(\sqrt L).\qedhere
\]
\end{proof}

\begin{proof}[Proof of Theorem~\ref{thm:ord-linear}]
\emph{Upper bound.}
For even $b$ put $a=b/2$ and $N=b+1$. Work with the nearest $N$ items
on either side of $k$, padding on the far left with ones and on the
far right with zeros if needed. Marginalization and this padding preserve
the order condition. The padding needs no actual inspections and
does not affect gains. Write $A(u)$ for the zeros among the nearest
$u$ left items, counted from $k$ outwards, and $B(v)$ for the ones
among the nearest $v$ right items, counted from $k+1$ outwards.
Put $\varepsilon=E_{2N}$. On every interval, the number of ones
before any cut falls below the proportional share of the interval
total by at most $\varepsilon$.

Fix the realized labels. The boundary policy gains
$r=\#\{\ell\ge1:i_\ell+j_\ell\le N\}$ by the pathwise identity.
Consider the fixed batch of $a$ items on each side using the original
order among unread items. Suppose $A(a)\ge B(a)$. The opposite case
follows by reversal and complementation, which preserve both gains
and the chord deviations defining $\varepsilon$.
The fixed gain equals $B(z)$ with $z=a+A(a)-B(a)$, since
$A(a)-B(a)$ additional slots go to the next unread right items.

Only $r>B(z)$ requires analysis. Then $j_r>z\ge a$, so $x=i_r\le a$.
Set $D=N-x$, $H=D-a$, and $T=r-B(a)$. We have
\[
 A(x)=r,\qquad B(D)\ge r,\qquad a+T\le z<D .
\]
The interval comprising the nearest $x$ left items and $D$ right
items contains at least $x$ ones. Its first $x$ positions contain
$x-r$ ones, so $r\le xD/N+\varepsilon$. Cutting the first $D$
right items after $a$ positions gives
\[
 T\le rH/D+\varepsilon\le (x/N)H+2\varepsilon.
\]
Cutting the right interval from position $a+1$ through $D$ after
position $z$ gives
\[
 B(z)-B(a)\ge \frac{z-a}{H}\bigl(B(D)-B(a)\bigr)-\varepsilon
             \ge T^2/H-\varepsilon .
\]
Thus $r-B(z)\le T(1-T/H)+\varepsilon$.
The function $t(1-t/H)$ on $[0,H]$ is one-Lipschitz and increases
up to $H/2$. Since $u=x/N\le1/2$ and $H=N(1/2-u)+1/2$,
\[
 r-B(z)\le H u(1-u)+3\varepsilon
 \le N\max_{0\le v\le 1/2}v(1-v)(1/2-v)+1/8+3\varepsilon.
\]
The maximum is $\sqrt3/36$ at $d=(3-\sqrt3)/6$.
Take expectations and use Lemma~\ref{lem:ord-chord}. For odd $b$,
the boundary policy gains at most one more hit than at $b-1$, while
the fixed optimum cannot decrease.

\emph{Lower bound.}
Let $n=2b$, $k=b$ and $m=\lfloor bd\rfloor$. In the first component
the initial $b-m$ items are surely positive and the remaining $b+m$
items are independent Bernoulli variables of mean $d$.
The second component is its reversal and complementation. Give the
components equal weight. Each component and the mixture preserve order.

For any fixed batch inspecting $t$ items with random labels in the first component,
write $S\sim\operatorname{Bin}(t,d)$. There are at least $m$ unread
items with random labels, so the expected gain over the initial prefix is
\[
 \mathbb E[\min(S,m)+d(m-S)_+]-dm
 =(1-d)\mathbb E\min(S,m)\le d(1-d)t .
\]
The same formula holds in the other component by symmetry. The counts
of random inspections in the two components sum to at most $b+2m$,
because their random regions overlap in only $2m$ positions. Hence
the fixed optimum gains at most $d(1-d)(b/2+m)$ in the mixture.
In each component the same boundary policy is optimal, so it gains
at least as much as inspecting $b$ items with random labels in that component.
Taking $t=b$ in the formula gives $d(1-d)b-O(\sqrt b)$ by
$\mathbb E|S-bd|\le\sqrt{bd(1-d)}$. The gap is at least
$d(1-d)(1/2-d)b-O(\sqrt b)$, as required.
\end{proof}

\paragraph{Why one cutoff matters.}
Take two blocks of $2b$ items separated by a single item and weight
the two block midpoints equally. With probability one half the first
block consists of independent fair bits and everything else is zero.
Otherwise the last block consists of independent fair bits and
everything else is one. Both laws preserve order. In either component
only the midpoint of the random block can benefit. Each of at most
$b$ inspections there adds $1/4$ in expectation at that cutoff,
by the preceding calculation with $m=b$ and $d=1/2$.
Every fixed batch therefore gains at most $b/16$ on average.
Inspecting the separator first reveals the component and permits a
gain of $(b-1)/8$ by spending the remaining budget on the random block.
The gap is at least $b/16-1/8$, exceeding the single-cutoff leading
coefficient asymptotically.

\paragraph{Finite checks.}
Exhaustion of all binary panels of lengths one through ten, including
the two trivial cutoffs, gave \zzpaths{} panel, cutoff and budget triples.
Both boundary choices gave the pathwise formula at every reachable
state. For the \zzeven{} triples with positive even budget, direct
ranking verified the fixed-batch identity and, whenever the sequential
gain was larger, the bound using the three chord deviations.
These checks use no model for the labels.

\section{Two batches under dependence}\label{app:two}
We prove the two-batch claim in \cref{th:prices}. A batch is chosen in full before any of its answers arrive. The second batch may be any function of the first transcript.

\subsection{A randomized rule with a panel-wise guarantee}
Fix all labels. As in \cref{thm:ord-linear}, pad on the left with ones and on the right with zeros, so each side has at least $b$ positions. The answers on these virtual positions are free. For integers $u,v\ge0$, $A(u)$ and $B(v)$ count zeros going left from $k$ and ones going right from $k+1$. For $c\le b$ put
\[
 M_c=\max_{0\le x\le c}\min\{A(x),B(c-x)\}.
\]
The clock in \cref{th:clock} says that $M_c$ equals the boundary gain with $c-1$ probes for $c\ge1$. Thus $G_b-M_{b-t}\le \lceil(t+1)/2\rceil$ since successful pairs are separated by at least two time steps. The same bound holds for $t=b$.

Draw $t$ independent uniform indices from the nearest $2b$ positions, with replacement. Buy each distinct real index once. Estimate each count by its sampled count with multiplicity times $2b/t$. To bound the maximum absolute error $Z$ over both curves and all their arguments, code a left zero by its distance and every other draw by infinity, and similarly for right ones. Each estimated curve divided by $2b$ is an empirical CDF on the finite arguments. The Dvoretzky--Kiefer--Wolfowitz inequality \citep{massart} and a union bound give
\[
 \Pr(Z>2bu)\le 4e^{-2tu^2},\qquad \E Z=O(b/\sqrt t).
\]
Choose a maximizing split for the estimated $M_{b-t}$ and inspect all missing real items in its two prefixes. Break ties at the lower midpoint of the maximizing interval, which exists by monotonicity of the two counts in opposite directions. Unspent budget can be used anywhere in this second batch. With just the two prefixes revealed, every matched pair contributes at least one extra hit. In fact, if the left prefix has more zeros than the right has ones, all these ones enter and the remaining vacancies are filled on the right. In the reverse case all the zeros are replaced. Revealing additional labels can only increase or preserve realized hits under our terminal order, by moving a one up or a zero down. Thus the gain is at least $M_{b-t}-2Z$ and the expected shortfall at most
\[
 \lceil(t+1)/2\rceil+2\E Z=O(b^{2/3})
 \quad\text{for }t=\lceil b^{2/3}\rceil.
\]
The expectation here is over the algorithm alone. The argument controls shortfall relative to the boundary policy on any binary vector. Under \eqref{eq:ord} that policy attains the sequential optimum in expectation.

\subsection{Why even a known mixture requires the same order of loss}
Take $n=2b$, $k=b$, $m=\lfloor b/3\rfloor$, $h=3/8$ and $\eta=b^{-1/3}$. Use a uniform mixture of three product laws. Each has success probability $1-a$ on the left, $h$ for the nearest $m$ on the right and $d$ on the far right. The parameters $(a,d)$ are
\[
 (1/4,1/4+\eta),\quad (1/4,1/4-\eta),\quad (1/20,0).
\]
Take $b$ sufficiently large. All three share the same order. The boundary policy is optimal in each component separately. This permits comparison to a different informed purchase in each component even though the strategy is given only the mixture.

Fix the random seed of any two-batch strategy, allowing padding to the full budget. We can use the terminal order of \cref{th:pivot}. Let $t$ be the number of far-right items in the first batch and $X$ the total number of left items purchased. Here $t$ is fixed, and $X$ is determined before any second-batch answers arrive. Write $F,L$ for the numbers of purchased left zeros and right ones. Under any one component, conditional on the transcript, the expected gain over the initial prefix is at most
\[
 g(F,L)=\min\{h F+(1-h)L,\ (1-a)F+a L\}.
\]
For $F\ge L$ there are $F-L$ vacancies to be filled on the right, each worth at most $h$. For $F<L$, the $L-F$ extra positives each displace an unread item of mean $1-a$. The conditional independence used here holds within a component even after adaptive inspection.

The expected absolute error in replacing $F$ by $aX$, or $L$ by the sum of the chosen right probabilities, is at most $\sqrt b/2$ each. In inspection order the errors are sums of bounded martingale differences with total second moment at most $b/4$. The function $g$ is increasing and one-Lipschitz in each argument. In either of the first two components the mean gain is therefore at most
\[
 \E f_d(X)+O(\sqrt b),\quad f_d(x)=g(ax,(h-d)m+d(b-x)).
\]
The bound on the second coordinate uses at most $m$ near items. The two affine pieces meet at
\[
 x_d=\frac{(h-d)m+db}{a+d}.
\]
Their slopes, in order, tend to $1/8$ and $-1/16$. Thus the deficit from the peak is at least $c_0|X-x_d|$ for an absolute $c_0>0$. The peak itself is attainable up to $O(\sqrt b)$ by purchasing the nearest $\lfloor x_d\rfloor$ left items and the remaining budget on the nearest right items. Indeed $x_d/b\to7/12$, so all $m$ near items are used. The two random counts are balanced up to expected absolute error $O(\sqrt b)$ and the realized gain is at least their minimum. Moreover $x'_d=(ab-(a+h)m)/(a+d)^2$ is asymptotic to $b/6$, so $|x_{d_+}-x_{d_-}|=\Omega(b^{2/3})$.

In the third component the far-right observations buy no successes. Use the same argument with $g(ax,h(b-t-x))$. Its peak is $3(b-t)/68$, while using the full budget with no far probes gives $3b/68-O(\sqrt b)$. The required number $2b/17+O(1)$ of near-right items fits. Thus $t\ge c_1 b^{2/3}$ incurs the claimed loss in the third component, for any fixed $c_1>0$.

Otherwise the first two components induce first-transcript laws differing only on $t$ Bernoulli trials. Their relative entropy is at most $t(d_+-d_-)^2/(d_-(1-d_-))$, by $\log u\le u-1$. Choose $c_1$ small enough that the total variation distance is at most $1/2$ by Pinsker's inequality. On the common part of the two transcript laws, of mass at least $1/2$, $X$ is the same function of the transcript. By the triangle inequality,
\[
 \E_+|X-x_{d_+}|+\E_-|X-x_{d_-}|\ge |x_{d_+}-x_{d_-}|/2 .
\]
The mixture loss is therefore $\Omega(b^{2/3})-O(\sqrt b)$ in either case. Other component losses are nonnegative by sequential optimality. The bound is uniform in the seed, completing the proof.

\section{Any fixed number of batches under independence}\label{app:indrounds}
Let $\Delta^{\rm ind}_{b,r}$ denote the worst gap for \emph{one} cutoff between optimal fully sequential and optimal at-most-$r$-batch expected hits under independent labels. Each batch may depend on all earlier batches and must be specified before any of its own answers arrive. Throughout this section $r$ is fixed.
\begin{theorem}\label{th:indrounds}
For every fixed integer $r\ge1$, as $b\to\infty$,
\[
 \Delta^{\rm ind}_{b,r}
 =\Theta_r\!\left(b^{2^{-r}}(\log b)^{1/2-2^{-r}}\right).
\]
\end{theorem}
In particular, for two batches the order is $(b\log b)^{1/4}$. The constants need not be uniform in $r$.

\subsection{Upper bound by narrowing the possible split}
Retain the prefix counts $A(x)$ of left zeros, $B(y)$ of right ones and padding convention from \cref{app:two}. On integer splits $0\le x\le b$ put
\[
 f(x)=A(x)-B(b-x),\quad
 v(x)=\min\{A(x),B(b-x)\}.
\]
The sequential gain exceeds $\max_x v(x)$ by at most one by the clock. Buying both prefixes for a split earns at least $v(x)$ extra hits. We localize the maximizer while retaining the option to buy either prefix up to any remaining split.

Initially $[l,h]=[0,b]$. At a round's start we know the left prefix through $l$ and the right prefix through $b-h$. We have bought no items beyond them. Conditional on the history, uninspected labels are independent with unchanged means. For $l\le x\le h$ let $d(x)$ be the conditional mean of $f(x)$ and set
\[
 W=d(h)-d(l).
\]
This is the total expected number of left zeros and right ones in the two still optional portions, initially at most $2b$. It bounds the conditional variance of every $f(x)$. The increments of $d$ lie in $[0,2]$.

In each round except the last put $L=\log(b+1)$ and $g=8(\sqrt{WL}+L)$. Bernstein's inequality for sums of independent centered variables bounded by one and a union bound give
\[
 \Pr\!\left(\max_{l\le x\le h}|f(x)-d(x)|>g
       \mid \text{history}\right)
 \le 2(b+1)\exp\!\left(\frac{-g^2}{2(W+g/3)}\right)
 \le 2(b+1)^{-4}.
\]
Set
\begin{align*}
 l'&=\max(\{l\}\cup\{x\in[l,h]:d(x)<-g\}),\\
 h'&=\min(\{h\}\cup\{x\in[l,h]:d(x)>g\}).
\end{align*}
The new interval is nonempty by monotonicity. On the good event, if $l'>l$ then $f(l')<0$, so $v$ equals the nondecreasing $A$ through $l'$. Similarly if $h'<h$, $v$ is nonincreasing from $h'$ onwards. Thus the new interval retains the old maximum. Extend the two prefixes to $l'$ and $b-h'$ in this batch. On the retained interval, the observations only shift $d$ by a common random constant. The new $W$ is therefore $d(h')-d(l')\le2g+4$, by the increment bound or trivially if the interval is a singleton. This deterministic bound holds even after a bad event.

In the last round choose a split in the remaining interval maximizing the minimum of the two conditional mean counts, and complete its prefixes. The two centered count curves, each traversed in order of increasing prefix length, are martingales conditional on the current history. Each has terminal variance at most $W$, hence expected maximum absolute deviation at most $2\sqrt W$ by Doob's $L^2$ inequality. The expected loss within this interval is at most $8\sqrt W$, by comparing the true and estimated minima at their respective maximizers. Losing the global maximum in an earlier round contributes at most $2b(r-1)(b+1)^{-4}$ in expectation. Iterating $W\mapsto 16\sqrt{WL}+16L+4$ for $r-1$ rounds starting at $2b$ gives
\[
 W=O_r\!\left(b^{2^{1-r}}L^{1-2^{1-r}}\right).
\]
This proves the upper bound. All selected splits are nested in the sense that bought prefixes only grow. The total inspection count is at most $b$.

\subsection{Lower bound by residual imbalance}
Take $n=2b$, $k=b$ and success probabilities $3/4$ on the left and $1/4$ on the right. Let $F$ count inspected left zeros and $J$ inspected right ones. A strategy padded to $b$ purchases has $\E(F+J)=b/4$. Its optimal terminal order gives conditional gain in expectation
\[
 \min(F,J)+|F-J|/4=(F+J)/2-|F-J|/4.
\]
Indeed each surplus vacancy receives a right item of mean $1/4$, or each surplus known positive displaces a left item of mean $3/4$. Hence expected gain is $b/8-\E|F-J|/4$. Sequential inspection can keep $|F-J|\le1$ by buying from the side with lower count, breaking ties arbitrarily.

It remains to bound the terminal absolute imbalance. Each bought item adds a fresh Bernoulli$(1/4)$ variable with sign chosen by the side. For $s$ purchases in a single batch and fixed signs, let $U_s$ be their signed sum and $U'_s$ an independent copy. Then $T_s=U_s-U'_s$ is a sum of $s$ independent symmetric variables, each distributed as the difference of two independent Bernoulli$(1/4)$ variables. This law is independent of the signs. For any initial imbalance $a$ and allowance $t\ge0$ the triangle inequality gives
\[
 \E (|a+U_s|-t)_+
 \ge \tfrac12 \E (|T_s|-2t)_+.
\]
There are absolute constants $\alpha,\rho>0$ such that
$\Pr(T_s\ge\alpha\sqrt{s})\ge\rho$ for all $s\ge1$.
Indeed $\E T_s^2=3s/8$ and $\E T_s^4=O(s^2)$ by independence, so apply Paley--Zygmund to $T_s^2$ and use symmetry.

Write $\phi_r(B)=B^{2^{-r}}(\log B)^{1/2-2^{-r}}$. We prove by induction that with $B$ purchases in at most $r$ batches, expected terminal absolute imbalance is $\Omega_r(\phi_r(B))$ uniformly in the starting imbalance. We may condition on all random seeds. The case $r=1$ follows from the preceding bound at $t=0$. For $r\ge2$, let $t$ be the number of purchases left after the first batch, chosen before seeing its answers. When $t\ge c\sqrt{B\log B}$ for a fixed small $c>0$, the induction hypothesis applies conditional on that batch. It gives the claim since
\[
 \phi_{r-1}(c\sqrt{B\log B})=\Theta_r(\phi_r(B)).
\]

Otherwise $s=B-t\ge B/2$ for large $B$. Whatever happens later, the terminal absolute imbalance is at least $(|a+U_s|-t)_+$. Partition the $s$ summands of $T_s$ into $m=\lfloor \gamma\log B\rfloor$ independent groups of sizes differing by at most one, for $\gamma>0$ small enough that $\rho^m\ge B^{-1/8}$. With at least this probability every group sum exceeds or equals $\alpha$ times the square root of its size. On that event
\[
 T_s\ge \alpha m\sqrt{s/(2m)}
 \ge c_0\sqrt{B\log B}
\]
for an absolute $c_0>0$. Choose $c<c_0/4$. By symmetrization the expected terminal absolute imbalance is $\Omega(B^{3/8}\sqrt{\log B})$, sufficient for every $r\ge2$. This completes the induction. Applying it at initial imbalance zero and comparing with the sequential strategy proves the lower bound.

\section{One batch under independence}\label{app:block}
\subsection{Contiguous optimal purchases}

We prove \cref{th:block}, allowing weights $w_k$ on depths, nonnegative with interval support and log-concave there. The single-cutoff case is a point mass. Write $W$ for the budget here to free the letter $b$ for an endpoint. Set $H(u)=\sum_k w_k\min(k,u)$. For each fixed batch $Q$ write $S_Q$ for its number of successes. Counting posterior means above each threshold as in \cref{app:rounding}, the optimal weighted value after buying $Q$ is
\[
 F(Q)=\int_0^1 \E H\bigg(S_Q+\sum_{i\notin Q}\one\{p_i\ge t\}\bigg)\,dt.
\]

\textbf{Proof.} First suppose scores are strictly decreasing and lie in $(0,1)$. Choose an optimum of minimum span. If there is a gap let $a>b$ be the scores of its two extreme purchased items and $g$ the score of an unread item between them. Keep $Q_0$ containing the other purchased items and abbreviate $F(Q_0\cup\{a,b\})$ as $F(a,b)$, identifying the three items by their scores. Let $S$ be the observed-positive count on $Q_0$ as a random variable. Write $G$ for an independent Bernoulli variable of mean $g$ and $U(t)$ for the count of unread scores above threshold among items outside $Q_0$ and the triple. Put $R=U(g)$ and $X(t)=U(t)+1\{g\ge t\}$.

Use forward differences $\Delta H(x)=H(x+1)-H(x)$ and define
\[
d(j)=\mathbb E\Delta H(S+j),\quad c(j)=d(j)-d(j+1),\quad
D_z(j)=(1-z)d(j)+z d(j+1).
\]
Thus $D_z$ is the mean first difference when the other purchased endpoint has probability $z$. Directly subtracting the threshold integrals gives
\[
\frac{F(a,g)-F(a,b)}{g-b}
=\int_0^1 D_a(X(t))\,dt
-\frac{1}{g-b}\int_b^g\mathbb E_G D_a(U(t)+G)\,dt.
\]
Indeed, at each threshold first change the purchased Bernoulli parameter from $b$ to $g$, then replace the unread score $g$ by $b$. The latter removes a contribution on $(b,g]$. Because $U(t)\ge R$ on that interval and $D_a$ decreases weakly, the right side is at least
\[
\int_0^1 D_a(X(t))\,dt - \mathbb E_G D_a(R+G).
\]
Changing $a$ to $g$ in the same way, now adding an unread contribution on $(g,a]$ where $U(t)\le R$, yields
\[
\frac{F(g,b)-F(a,b)}{a-g}
\ge \mathbb E_G D_b(R+G)-\int_0^1 D_b(X(t))\,dt.
\]

The sequence $c(j)=\E w_{S+j+1}$ is log-concave and has interval support. Start with the weight sequence, extended by zero. Averaging over a Bernoulli replaces a sequence $v_j$ by $u v_j+v v_{j+1}$ for nonnegative weights $u,v$. In its log-concavity difference the squared terms are nonnegative by the old inequalities, and the mixed term is $uv(v_jv_{j+1}-v_{j-1}v_{j+2})\ge0$ by monotonicity of successive ratios on the support. The notation $v$ here as a weight is independent of the sequence $v_j$.

Now $D_z(j)-D_z(j+1)=(1-z)c(j)+zc(j+1)$. Wherever its denominator is positive, the ratio
\[
\frac{D_a(j)-D_a(j+1)}{D_b(j)-D_b(j+1)}
\]
is positive and nonincreasing in $j$. This follows by writing the ratio as an increasing function of $c(j+1)/c(j)$ since $a>b$, with boundary ratios taken by limits. When the denominator is zero both first differences vanish. Consequently some $\lambda>0$ makes $D_a(j)-\lambda D_b(j)$ smallest at both $j=R$ and $R+1$. Take the ratio at $R$ if defined, and otherwise any positive value between the nearest defined ratios to either side, with the obvious one-sided choices.

Add the first lower bound to $\lambda$ times the second. The result is nonnegative because $R+G$ is supported on the two minimizing integers while $X(t)$ is integer-valued. At least one replacement cannot decrease $F$. It strictly reduces the span, a contradiction. Trivial sizes zero and one require no replacement. Perturbing scores in the prescribed order and using continuity of the maximum over the finite family of blocks extends the conclusion to ties and probabilities zero or one. This proves the proposition.

Merely having positive weights throughout an interval is insufficient. With scores $(5,4,3,2,1)/6$ and a purchase of two, the sum over depths one and four is uniquely maximized by purchasing positions two and four. Its value is $\zztwoendsbest$, compared with $\zztwoendsblock$ for the best block. With weights $(2,1,1,2)$ on depths one through four, the same optimum yields $\zzweightedbest$, versus $\zzweightedblock$ for the best block. The supplement enumerates these values using rational arithmetic.

\paragraph{Binary search among blocks.}
Write $B_j$ for the block of $W\ge1$ positions after the first $j$ scores. To compare $B_j,B_{j+1}$, condition on the number $S$ of positives among their $W-1$ common positions. Put $r=k-S$. The difference in their conditional expected hits at $k$, left block minus right block, is
\[
 (p_{j+1}-p_{j+W+1}) f_j(r),\qquad
 f_j(r)=
 \begin{cases}
 1-p_r,&1\le r\le j,\\
 -p_{W+r},&r\ge j+2,\\
 0,&\text{otherwise},
 \end{cases}
\]
with scores past $n$ set to zero. In the first case a positive replaces the $r$-th item in the initial segment. At $r=j+1$ the two boundary items are interchangeable. In the second case a negative brings one more item from the suffix into the list. Couple adjacent common blocks by replacing a single Bernoulli trial by one of weakly lower probability. Thus $r'$ at the next step is either $r$ or $r+1$, with $f_{j+1}(r')\ge f_j(r)$ by inspection of the three cases. For $W=1$ there is no common trial and $r'=r$. The expected coefficients summed with any nonnegative weights are nondecreasing. Search for the first nonnegative coefficient, using the last block if there is none. Tied probabilities can make the difference zero even when the coefficient has not changed sign.

Writing $h$ for the largest requested depth, for uniform weights on an interval, prefix sums give the sum of $f_j(k-S)$ over all requested $k$ in constant time for a given $S$. With direct convolution for the distribution of $S$, binary search requires $O(n+W^2\log(h+1))$ arithmetic operations after sorting. Only the first $\min(n-W,h)+1$ starts need be considered. The reported experiments evaluate block values using a shared polynomial computation over all candidate starts, with direct convolution as a cross-check (see \cref{app:probe-replay}). The search argument concerns the best block, which need not be globally optimal for arbitrary weights.

\paragraph{When a fixed batch is enough even with adaptation.}
For the full menu $1,\ldots,n$, loss in total hits compared with perfect information is exactly the number of negative-before-positive inversions. Conditional on a history of adaptively acquired labels the remaining trials are still independent. With positives first and negatives last, sorting the unread set $U$ by score incurs conditional mean loss $\sum_{i<j,\ i,j\in U}(1-p_i)p_j$. Each realized unread set costs at least the best fixed unread set of that size. Thus an optimal fixed block is also optimal under adaptive inspection with a hard budget on this particular menu. The full-menu objective is equivalent to a special case of scheduling after probing \citep{schedule}, with unit job weights and processing time one minus the label.

This conclusion fails in general for one prescribed depth. With scores $(6,5,4,3,2,1)/7$, depth three and three purchases, the best fixed value is $\zzsixfixed$. Buy position three first. On a positive buy positions two and four, and on a negative buy positions four and five. This earns $\zzsixadaptive$ in expectation.

\subsection{Pricing the second batch at a finite budget}
\label{app:finite}
Suppose labels are independent, and first take $1\le b\le\min(k,n-k)$.
For other budgets pad the two sides with known ones and zeros and increase
the quota by the number of added ones. The optimal values rise by the number of added ones and the gaps are unchanged.
A policy on the padded problem is feasible on the original list by answering
dummy requests for free, including all dummy ones and excluding all dummy
zeros at ties.

As in the block search, $B_j$ buys ranks $j+1,\ldots,j+b$.
Let $F_j$ be its expected hits and $V_\infty$ the sequential optimum.
It suffices to consider starts $a=k-b$ through $c=k-1$. For $j<a$ the adjacent coefficient is nonpositive since $S_j\le b-1$. For $j\ge c$ it is nonnegative since $S_j\ge0$.
For each adjacent pair, $a\le j<c$, define
\[
 S_j=\sum_{i=j+2}^{j+b}Y_i,\qquad
 M_j=j+1-k+S_j,\qquad d_j=p_{j+1}-p_{j+b+1}.
\]
Write $r=k-S_j$ and use the adjacent comparison coefficient
\[
 X_j=f_j(r)=
 \begin{cases}
  1-p_r & M_j>0,\\
  0 & M_j=0,\\
  -p_{b+r} & M_j<0 .
 \end{cases}
\]
Thus the conditional advantage in \cref{th:radius} is $Z_j=d_jX_j$, and $F_j-F_{j+1}=d_j\E X_j$. Write $x^+=\max(x,0)$ and
$x^-=\max(-x,0)$.

\begin{theorem}[Exact cost of restricting the block starts]\label{th:finite}
For $a\le l\le h\le c$, first buy the intersection
$Q=\{h+1,\ldots,l+b\}$.
Then complete a block $B_u$, $l\le u\le h$, maximizing conditional expected hits.
Its expected shortfall from $V_\infty$ is
\begin{align}
 R(l,h)={}&\sum_{j<l}d_j\E X_j^+
        +\sum_{j\ge h}d_j\E X_j^- \notag\\
 &+\sum_{l\le j<h}d_j\E\min\{\E[X_j^+\mid Y_Q],\E[X_j^-\mid Y_Q]\}.
 \label{eq:finitecost}
\end{align}
All sums range over $a\le j<c$. For $l=h$ this is the exact price of
a fixed block. Relaxing the second purchase to an optimal block on the
unread list can only reduce the shortfall.
\end{theorem}

\begin{proof}
First show
\[
 V_\infty=F_a+\sum_{a\le j<c}d_j\E X_j^-.
\]
The claim holds for $b=1$. Inspect rank $k$ first, an optimal choice by
Pivot. Every block considered contains $k$, and every adjacent pair has
it in common. Given $Y_k=y$, delete that item, reduce the quota by $y$
and the budget by one. The child starts range from $a+1-y$ to $c-y$.
The conditional block values include the same offset $y$. All remaining
adjacent comparisons have unchanged endpoints and coefficients, since
$k-S_j$ is unchanged in the compressed problem. For $M_j>0$, $r<k$ so the relevant left score is unchanged. For $M_j<0$ the old $b+r>k$ becomes $(b-1)+r$ with the same score.
If $y=0$, the omitted first comparison has $M_a\le0$, so its negative
part changes the conditional base value from $F_a$ to $F_{a+1}$, with
both values here taken conditional on $y$. If $y=1$, the omitted last
comparison has $M_{c-1}\ge0$ and its negative part vanishes. Apply induction
and average. Telescoping the adjacent differences gives the fixed-block
formula at every start $l$.

For each comparison inside $[l,h]$, $Q$ is contained in the common
positions. Its conditional difference is $d_j\E[X_j\mid Y_Q]$.
Removing $Q$ leaves consecutive blocks of size $h-l$ on the unread list.
The residual quota and the success count in every common part decrease by the same amount, leaving $r=k-S_j$ unchanged in the adjacent formula. If $M_j>0$ the relevant left score precedes $Q$, and if $M_j<0$ the relevant right score follows $Q$ with its index reduced by $|Q|$. The compressed formula therefore gives the same coefficient even at tied endpoints. By the adjacent comparison argument the conditional coefficients are
nondecreasing. Hence the gain over $B_l$ is the sum of the negative
parts of these conditional differences. Subtract this gain from the
fixed-block formula and use the following identity.
For nonnegative $A,B$, $B-(A-B)^-=\min(A,B)$.
\end{proof}

\paragraph{A finite bound and a choice of the first batch.}
Put $m_j=\E M_j$, $D=\max_{a\le j<c}d_j$ (zero for an empty range).
Choose $g\ge0$ and retain exactly the comparisons with $|m_j|\le g$,
so that $j<l$ has $m_j<-g$ and $j\ge h$ has $m_j>g$. This defines
$l,h$ even if no comparisons remain.
Let $W=m_{h-1}-m_l$ when $l<h$ and zero otherwise. Then
\begin{equation}
 R(l,h)\le D\big(\E M_{l-1}^++\E M_h^-+\sqrt W\big),
 \qquad W\le 2g,
 \label{eq:finitesimple}
\end{equation}
where absent terms are zero. The two endpoint expectations are
one-dimensional count calculations. In particular, for $b\ge2$,
\[
 R(l,h)\le D\left(2\int_g^\infty e^{-2x^2/(b-1)}\,dx+\sqrt{2g}\right).
\]
The choice $g=\tfrac12\sqrt{(b-1)\log b}$ gives the optimal worst-case
order $O((b\log b)^{1/4})$. One may instead compare several radii using
\eqref{eq:finitecost}, including a best fixed block to guarantee its
model value.

\begin{proof}
The count increments satisfy
$M_j-M_{j-1}=1-Y_{j+1}+Y_{j+b}$.
If $M_j\ge1$ and $Y_{j+1}=0$, its positive part increased by at least one.
Since $Y_{j+1}$ is independent of $M_j$ and $X_j^+\le
(1-p_{j+1})\mathbf 1\{M_j\ge1\}$,
\[
 \E X_j^+\le\E(M_j^+-M_{j-1}^+),\quad
 \E X_j^-\le\E(M_j^--M_{j+1}^-).
\]
The second inequality uses $Y_{j+b+1}=1$.
At $a,c-1$ take $M_{a-1}^+=M_c^-=0$.
Telescoping gives the two outside terms. Hoeffding's inequality on
$b-1$ trials bounds each by the displayed tail integral.

Inside the retained range the same inequalities hold conditional on $Y_Q$
because both endpoints used at comparison $j$ are still unread.
For each $j$ with negative conditional mean of $M_j$, bound the minimum
in \eqref{eq:finitecost} by the positive part term. Use the negative part
term for the remaining suffix. Telescoping leaves at most the expected
positive part at the last negative mean and the expected negative part at
the first nonnegative mean, conditionally. Each is bounded by half the
conditional standard deviation by centering and Cauchy--Schwarz.
The unread terms of $S_j$ have total variance at most
\[
 \sum_{i=j+2}^h(1-p_i)+\sum_{i=l+b+1}^{j+b}p_i
 \le\sum_{i=l}^{h-2}(1-p_{i+2}+p_{i+b+1})=W.
\]
These bounds hold for every first transcript.
\end{proof}

\section{The sharp two-batch constant under independence}\label{app:sharp-two}

\begin{theorem}\label{th:sharp-two}
For a single cutoff and independent Bernoulli labels,
\[
 \Delta_{b,2}^{\rm ind}\sim
 \frac{(b\log b)^{1/4}}{2^{3/4}\sqrt\pi}.
\]
\end{theorem}

Write $L=\sqrt{b\log b}$ and $a_0=1/\sqrt8$.
The upper bound retains adjacent comparisons at radius about $a_0L$.
The lower bound forces the last batch to carry nearly $2a_0L$ variance.
All limits in $b$ below hold with the parameters of the construction fixed.

\subsection{Upper bound}
Use the notation and padding of \cref{th:finite}. Set
$g=\sqrt{(b-1)\log b/8}$. The two outside sums in \eqref{eq:finitecost}
are at most $2\int_g^\infty e^{-2x^2/(b-1)}\,dx=o(\sqrt L)$ by the
endpoint argument in \eqref{eq:finitesimple}. We sharpen the inside estimate.

For $x\ge0$ let $H_g(x)$ be the supremum of $\Pr(T-\E T\ge x)$ over
finite sums of independent Bernoulli variables with variance at most $2g$.
Complementing the variables handles the lower tail as well. We have
\begin{equation}\label{eq:shape-tail}
 \int_0^\infty H_g(x)\,dx\le(1+o(1))\sqrt{g/\pi}.
\end{equation}
Indeed for fixed $z>0$, the limit superior of $H_g(z\sqrt{2g})$ is at most
$1-\Phi(z)$, where $\Phi$ is the standard normal cdf. Take nearly maximizing
sums along a subsequence with variance divided by $2g$ converging to
$v\in[0,1]$. If $v=0$ use Chebyshev. Otherwise the Lindeberg central limit
theorem applies by boundedness, giving $1-\Phi(z/\sqrt v)$ in the limit.
Integrate using the bound $\min(1,1/z^2)$ and
$\int_0^\infty(1-\Phi(z))\,dz=1/\sqrt{2\pi}$.

Condition on the common batch. Within $l\le j<h$ write
$u_j=\E[M_j\mid Y_Q]$, $A_j=1-p_{j+1}$, $C_j=p_{j+b+1}$.
The conditional variance is at most $2g$ by the preceding argument.
Also $u_{j+1}-u_j=A_{j+1}+C_j$ for consecutive retained comparisons.
The fractions $A_j/(A_j+C_j)$ are nondecreasing wherever defined. When both are zero the comparison has zero loss.
Thus some $\alpha\in[0,1]$ satisfies
\[
 A_j\le\alpha(A_j+C_j)\quad(u_j<0),\qquad
 C_j\le(1-\alpha)(A_j+C_j)\quad(u_j\ge0).
\]
Drop $d_j\le1$. For $u_j<0$ the conditional minimum in
\eqref{eq:finitecost} is at most $A_j H_g(-u_j)$.
Except for the last such $j$, this is bounded by
$\alpha\int_{-u_{j+1}}^{-u_j}H_g(x)\,dx$.
For $u_j\ge0$ use $C_jH_g(u_j)$ and, except at the first such index,
$(1-\alpha)\int_{u_{j-1}}^{u_j}H_g(x)\,dx$.
Indeed $A_{j+1}\ge A_j$ and $C_{j-1}\ge C_j$, so both forward and backward mean increments dominate $A_j+C_j$ when
defined. The two possible exceptions cost at most two. Summing and using
\eqref{eq:shape-tail} gives a uniform upper bound
$(\sqrt{a_0/\pi}+o(1))\sqrt L$.

\subsection{Lower bound}
Fix small $q>0$, set $\delta=q^{3/2}$, and choose $0<\rho<a_0$.
Put
\[
 m=\left\lceil\frac{a_0 L}{q+\delta}\right\rceil,\qquad
 r=\rho L/\delta+O(1),\qquad c=b-2m-r,
\]
taking $r$ integral so that $c$ is even. For large $b$ consider five
successive groups, with the cutoff at the middle of the central group.
\[
\begin{array}{c|ccccc}
 &\text{outer left}&\text{inner left}&\text{central}&\text{inner right}&\text{outer right}\\
 \hline
 \text{size}&b&m&c&m&b\\
 \text{probability}&1-\delta&1-q&1/2&q&\delta
\end{array}
\]
Here $k=b+m+c/2$. Write
\[
 \beta=(q-\delta)/2,\qquad \gamma=1/2-q,\qquad
 \kappa=\beta/(q+\delta)<\gamma .
\]
The last inequality holds for small $q$ since $q^2<\delta(1-q)$.
Use exactly $b$ distinct inspections by padding and the optimal terminal
order. Both are without loss. A randomized policy is a mixture of deterministic policies, so a deterministic optimum suffices. Unused inspections can be added to the last batch and the extra answers ignored. For optimal output one can then only improve.

\paragraph{Loss accounting.}
Let $W$ be the total central positives minus $c/2$, $U$ the number of
unread central items and $V_L,V_R$ the numbers of unread inner items on
the two sides, with $V=V_L+V_R$. There are $r+U+V$ outer inspections.
Let $F$ count observed failures on the left outside the central group
and $J$ observed successes on the right outside that group.
Relative to the fixed benchmark
\[
 B=\frac k2+\sum_{p_i>1/2}(p_i-1/2)+\frac c4+mq+\frac{r\delta}2,
\]
a policy's loss $\mathcal L=B-\E H$ satisfies
\begin{equation}\label{eq:five-account}
 \mathcal L=\E[(1/4-\delta/2)U+\beta V+C],
 \qquad
 C\ge\gamma\big(|F-J-\widehat W|-U/2\big)_+.
\end{equation}
Here $\widehat W$ is the conditional mean of $W$ given the inspection
transcript. To see this, take the sum of all positive posterior premiums
above $1/2$, plus $k/2$. An inspection of item $i$ increases this sum
in expectation by $\min(p_i,1-p_i)/2$, conditionally on the decision
to inspect it. This gives the two unread penalties in
\eqref{eq:five-account}. The difference between the sum and the best
conditional hit count is $C$. After including observed positives and
all unread left items outside the center, the number of unfilled slots,
possibly negative, is $U/2+F-J-\widehat W$. The $U$ unread central
items cost no premium. Each remaining excess or deficit costs between
$\gamma$ and $1/2$ per item. In particular if $U=0$,
$C\le |F-J-W|/2$.

\paragraph{A sequential comparison.}
Put $A=(|W|-\delta r)_+$.
We claim
\begin{equation}\label{eq:five-seq}
 \mathcal L_\infty=B-V_\infty\le\kappa\E A+o(\sqrt L).
\end{equation}
Read the central group first. On $W>\delta r$, leave
$x=\min(m,\lfloor A/(q+\delta)\rfloor)$ inner right items unread.
Read every other inner item and $r+x$ outer left items. Reflect the
rule for $W<-\delta r$. Given $W$, the resulting $F-J-W$ has variance
$O(L)$ and absolute mean at most
$(A-(q+\delta)m)_++O(1)$. We pay $\beta x\le\kappa A$.
The $O(\sqrt L)$ fluctuation contributes $o(\sqrt L)$ after averaging
because $\Pr(A>0)=o(1)$. Also
$\E(A-(q+\delta)m)_+=o(\sqrt L)$ by integrating Hoeffding's bound for
$W$ beyond $(a_0+\rho)L+O(1)$.

On $|W|\le\delta r$, read all inner items, giving inner difference $I$.
Use the $r$ outer probes one at a time on the side that moves $F-J$
toward $W$, breaking ties arbitrarily. Each probe moves with independent
probability $\delta$. If $Z$ counts these moves, $Z$ is binomial with
parameters $r,\delta$, and the final absolute imbalance is at most
$1+(|I-W|-Z)_+$. For $|W|\le\delta r/2$ this has bounded conditional
expectation since $\E[(|I|+|Z-\delta r|)^2\mid W]=O(L)$ and the slack
$\delta r/2$ is of order $L$. For $\delta r/2<|W|\le\delta r$ the
conditional expectation is $O(\sqrt L)$ and the probability is $o(1)$.
This proves \eqref{eq:five-seq}.

\paragraph{Both inner groups must remain available.}
Consider an optimal two-batch procedure. The upper bound proved above and
\eqref{eq:five-seq} give $\mathcal L_2\le\kappa\E A+O(\sqrt L)=o(\sqrt b)$,
using Cauchy--Schwarz and $\Pr(A>0)=o(1)$.
Thus $\E U=o(\sqrt b)$ by \eqref{eq:five-account}. Unread central labels
are conditionally independent fair trials, so
$\E|W-\widehat W|\le\sqrt{\E U}/2=o(\sqrt L)$.
Using $1/4-\delta/2-\gamma/2=\beta$ in \eqref{eq:five-account} yields
\begin{equation}\label{eq:five-T}
 \mathcal L_2\ge \E T-o(\sqrt L),\qquad
 T=\beta(U+V)+\gamma|F-J-W|.
\end{equation}

Let $H_L,H_R$ count the inner positions on each side still unread
\emph{after the first batch}. These are deterministic. For $W>\delta r$,
put $x=\E[U+V\mid W]$. Conditional on $W$, an outside label remains
independent of its own inspection event, as that event is decided before
seeing the label. The expected inner contribution to $F-J$ is
$q\E[V_R-V_L\mid W]\le q\min(x,H_R)$. The outer contribution in
expectation is at most $\delta(r+x)$. Therefore with
$d=(A-\delta x-q\min(x,H_R))_+$,
\begin{align*}
 \E[T\mid W]-\kappa A
 &\ge\beta x+\gamma d-\kappa A\\
 &\ge\kappa q(x-H_R)_++(\gamma-\kappa)d\\
 &\ge c_1(A-(q+\delta)H_R)_+,
\end{align*}
where $c_1=\min(\kappa q/\delta,\gamma-\kappa)>0$. The last line uses
$A-(q+\delta)H_R\le\delta(x-H_R)_++d$.
For $W<-\delta r$ interchange the sides.
On $|W|\le\delta r$ the excess is simply $\E[T\mid W]$.
Thus the conditional excess is always nonnegative and its expectation
is $O(\sqrt L)$ by \eqref{eq:five-T} and the bound on $\mathcal L_2$.

Consequently
\begin{equation}\label{eq:five-mandatory}
 \liminf_{b\to\infty}\frac{\min(H_L,H_R)}{L}
 \ge\frac{a_0-\rho}{q+\delta}.
\end{equation}
Indeed if $H_R\le(a_0-\rho-\epsilon)L/(q+\delta)$ along a subsequence,
$W\ge(a_0-\epsilon/2)L$ forces excess of order at least $L$.
For each fixed $z>0$, $\Pr(W\ge zL)\ge b^{-2z^2+o(1)}$.
This follows by summing the binomial probabilities over the first
$\lfloor\sqrt b\rfloor$ integers above $zL$, each
$b^{-1/2-2z^2+o(1)}$ by Stirling's formula and $c/b\to1$.
Since $2a_0^2=1/4$, the excess would grow faster than $\sqrt L$.
The left side follows by symmetry.

\paragraph{Variance in the last batch.}
On $E=\{|W|\le\delta r\}$ we have $\E[\one_E V]=O(\sqrt L)$ by the
nonnegative excess calculation. Thus $E\cap\{V\le L^{3/4}\}$ has
probability tending to one. More explicitly, the preceding conditional
inequality and $A=0$ on $E$ give
\[
 \E T-\kappa\E A\ \ge\ \E[\one_E T]\ \ge\
 \gamma\E[\one_{E\cap\{V\le L^{3/4}\}}|F-J-W|].
\]
This step uses nonnegativity conditional on $W$ only. We can now change the conditioning.
Condition on the first transcript and on
all labels outside the two inner groups, including $W$. Both this event
and the entire second purchase are determined. The second batch reads
$t=H_L+H_R-V$ inner items. Its inner contribution to $F-J$ is a sum of
$t$ independent Bernoulli$(q)$ variables with fixed signs. For any shift
and any signs the expected absolute shifted sum is at least
\[
 (1-o(1))\sqrt{2tq(1-q)/\pi}\qquad(t\to\infty).
\]
Indeed for every sequence of signs the centered standardized sums
converge to a standard normal by the Lindeberg theorem. Their absolute
values are uniformly integrable by the second moment bound. An unbounded
standardized shift along a subsequence gives divergent cost by Jensen,
and every convergent sequence of shifts gives at least the centered
normal absolute moment in the limit.

Subtracting \eqref{eq:five-seq} from \eqref{eq:five-T}, retaining only the
excess on $E$, and using \eqref{eq:five-mandatory} now gives
\[
 \liminf_{b\to\infty}\frac{V_\infty-V_2}{\sqrt L}
 \ge\gamma\sqrt{\frac{4q(1-q)(a_0-\rho)}{\pi(q+\delta)}} .
\]
Let $\rho$ decrease to zero and then $q$ decrease to zero, recalling
$\delta=q^{3/2}$. The limit is $\sqrt{a_0/\pi}$, matching the upper
bound. No structure on either batch was imposed for the lower bound.

\section{Finite-budget implementation and checks}\label{app:num}
For an interval $[l,h]$ the first purchase has size $b-h+l$. Under independence only its number of successes matters. Enumerate this count and use the conditional distribution of the remaining labels to score the second batch. The restricted rule must finish a candidate from $[l,h]$. The relaxed rule runs Block on the entire unread list for $h-l$ more inspections. The latter search reduces to starts within the $2b$ items nearest the original cut. Indeed in the compressed list with residual quota $k-s$ and remaining budget $h-l$, one optimum lies between starts $k-s-(h-l)$ and $k-s$ by the sign of the adjacent comparisons. Since $s\le b-(h-l)$, none of those purchases needs an original rank before $k-b+1$ or beyond $k+b$.

For the empirical grid we include a single optimal block, the radius $\sqrt{(b-1)\log b}/2$ and the standard deviation of $M_j$ at the first comparison minimizing $|\E M_j|$, multiplied by each of
\[
 1/2,\ 3/4,\ 1,\ 5/4,\ 3/2,\ 7/4,\ 2,\ 5/2,\ 3 .
\]
Add $10^{-10}$ to the latter radii for boundary ties and remove duplicate windows. Grid maximizes the relaxed model value over these candidates before observing any labels. We also consider adding $g_*$ from \cref{th:sharp-two}. In exact arithmetic, the enlarged grid has shortfall at most $\min\{V_\infty-V_{\rm grid},R(l_*,h_*)\}$, where $V_{\rm grid}$ is the grid value and $[l_*,h_*]$ is the interval for $g_*$. The implementation keeps Grid unless the extra candidate exceeds its value (rounded to ten decimal places) by more than $10^{-9}$. For a given width the residual count laws across possible starts can be reused for every possible first count. The implementation takes $O(b^3)$ time and $O(b)$ working memory per candidate after sorting. The supplement implements the policy with two calls to a label service.

\paragraph{Tests against unrestricted optima.}
For $n=2b$, $k=b$ and $b\le4$ enumerate all decreasing (allowing ties) score vectors on the quarters grid. Additional random strictly ordered examples extend through $b=6$. The benchmark enumerates all first subsets and all second subsets conditional on the positive count. We compare every interval with \eqref{eq:finitecost} and check \eqref{eq:finitesimple}. Searching all windows with relaxed completion attains the optimum on all \zzsmall{} examples to tolerance $10^{-8}$. Among the \zztrivial{} examples with $b\le4$, a restricted completion with the best window also suffices and the relaxed grid matches on \zzearlygrid{}. On the remaining \zznontrivial{} examples the restricted optimum misses every time and the relaxed grid matches on \zzoldgrid{}. An independent integer check also sums over binary vectors with asymmetric quotas.

\subsection{Why the final purchase can leave a hole}\label{app:hole}
Let $n=10$, $b=k=5$ and $p_i=(11-i)/11$. Both optimal two-batch policies below can start by inspecting ranks $4,5,6$. They differ only when all three answers are negative.
\[
\begin{array}{lcccc}
 \text{Positives in the first batch}&0&1&2&3\\\hline
\rowsinput figs/ten.tex
\end{array}
\]
In the all-negative branch, rank 7 can be left unread and still returned if needed. Skipping it lets the buyer inspect rank 9. Enumerating all \zzexpairs{} ordered pairs of disjoint purchases of total size five, of which \zzexcontiguouspairs{} have contiguous union, gives optimal expected hits $\zzexcontiguous/11^6$ and $\zzexunrestricted/11^6$, respectively for contiguous and unrestricted unions. The difference $\zzexgap/11^6$ is small but strict. We optimize the second purchase separately at each first count before averaging, with no restriction on the first set in either search. The supplement verifies the policies on every label vector.

\subsection{Heterogeneous scores at larger budgets}
For each $b=5,\ldots,9$ we draw $15$ lists per family, keeping all draws. Sort $2b$ samples from a uniform law, a $\mathrm{Beta}(.4,.4)$ law, a $\mathrm{Beta}(1,4)$ law, or two separated bands. In the last case draw the upper count uniformly from $b-2$ through $b+2$ and sample uniformly within $[.58,1]$ and $[0,.33]$. We enumerate every first subset, then optimize by Block given its positive count. We cross-check both stages by subset recursion on the first draw of each family at $b=5$. \Cref{tab:stress} separates the benefit of choosing a radius from the question of whether the best first purchase has this form. We do not know whether an optimal window always exists.

\begin{table}[!htbp]
\centering
\caption{Expected hits lost to the optimal two-batch policy over \zzstress{} heterogeneous lists. Matches use tolerance $10^{-8}$. Each window policy uses optimal completion on the unread list.}
\label{tab:stress}
\begin{tabular}{lrrr}
\toprule
First purchase & Matches & Mean loss & Max loss\\\midrule
\rowsinput figs/stress.tex
\bottomrule
\end{tabular}
\end{table}

For two equal groups of $b$ items with probabilities $3/4$ and $1/4$, enumerate the first batch size and split. For each resulting imbalance, adding a right request in place of a left request shifts the terminal imbalance down under a monotone coupling. Expected absolute imbalance is minimized by the best conditional split. The supplement computes these values by convolution and compares small budgets against integer dynamic programming. We report optima up to numerical roundoff.
\begin{table}[!htbp]
\centering\small
\caption{Two-group model. Shortfalls from Pivot in expected hits. The optimal first batch size can be close to the entire budget. Grid uses relaxed completion.}
\begin{tabular}{@{}rrrrr@{}}\toprule
$b$ & Optimal first size & One batch & Optimal two & Grid\\\midrule
\rowsinput figs/symmetric.tex
\bottomrule\end{tabular}
\end{table}

\subsection{Additional numerical checks}\label{app:checks}
\paragraph{Checks by enumeration.}
For sorted probabilities on the sixths grid through $n=9$, a Bellman recursion checks both boundary actions at \zzstates{} nonterminal states. With strict descending probabilities $p_i=1-i/(n+1)$ through $n=11$, a second recursion optimizes over first probes and then enumerates subsets of all optimal first probes, checking the minimum number of rounds over all possible responses. A further check optimizes every nontrivial tail probability by enumerating all probes and all terminal subsets. It runs through every nonempty family of binary vectors at one fixed total that is closed under shifting a one earlier, for $n\le6$. It gives uniform mass to each family in turn. There are \zzideals{} families, \zztails{} root problems and \zzbells{} nonterminal comparisons. These laws suffice as generators at these sizes since the superlevel sets of an ordered probability mass at fixed total are such families. The code separately tests random ordered laws through $n=7$, as well as arbitrary label vectors for \cref{th:clock}.

\begin{table}[ht]
\caption{Exact small instances, rounded only for display. Left, the two equal groups of \cref{app:indrounds}, with sequential gain and loss from each batch limit. Right, the three regimes of \cref{app:two} using $\eta$ near $b^{-1/3}/8$ for finite illustration, with gain over the original prefix for one batch, two and fully sequential, and the two-batch loss.}
\centering\small\setlength{\tabcolsep}{3pt}
\begin{tabular}{rrrrrr}\toprule
$b$ & Seq. & Gap 1 & Gap 2 & Gap 3 & Gap 4\\\midrule
\rowsinput figs/toy.tex
\bottomrule\end{tabular}\hfill
\begin{tabular}{rrrrrr}\toprule
$b$ & $\eta$ & One & Two & Seq. & Gap 2\\\midrule
\rowsinput figs/mix.tex
\bottomrule\end{tabular}
\end{table}
For the two-group example, dynamic programming searches batch sizes and allocations by residual imbalance. For the three-regime example, the code enumerates the numbers purchased from each group in the first batch. For each possible triple of positive counts it evaluates all feasible second allocations with mixture weights updated by the entire first transcript. Exchangeability within groups makes this exhaustive. Both computations use integer arithmetic through optimization. They illustrate finite effects and do not establish asymptotic exponents.

\paragraph{Finite price checks.}
For sorted means and fractional inspection vectors on the thirds grid through five items with a positive integer budget, we checked the interlacing construction at \zzthresh{} prefix thresholds and the finite Jensen upper bound at \zzinteger{} nontrivial integer cutoffs. A separate deterministic test stresses the retained-interval argument in \cref{app:indrounds} with multiple choices of width on binary panels through six positions and half-grid probabilities. Of \zzchecks{} intervals, \zzgood{} satisfied the error condition and all such intervals retained a maximizing split. This tests the geometry independently of the concentration bound.

\section{Data and replay protocol}\label{app:probe-replay}

\subsection{Scope of the replay}
Each purchase reveals a recorded binary outcome for one target. All methods use the terminal ordering in \cref{sec:pivot}. Costs exclude eligibility screening, adjudication and training. If one transaction returns several categories, the separate binary budgets cannot be added to price such a service. We measure hits in the same population and record the number of positives among purchased labels separately. We recruited no new raters and measured no human response times.

\paragraph{Quotas and budgets.}
The primary comparison uses $k=\lceil 0.05n\rceil$ and $b=k$ inspections.
For each $\alpha\in\{0.01,0.05,0.10\}$ we also examine the grid
$k=\lceil\alpha n\rceil$ and $b\in\{\lceil k/4\rceil,\lceil k/2\rceil,k\}$.
Every quota is fixed before any answers are requested.
We start each comparison from the same unread list, with no information carried over from another method, quota, budget, or target.
All paid methods spend exactly $b$ labels.
Here $b\leq k$ and $k+b\leq n$, so every purchased positive fits and there are enough unread items to complete the collection.

\subsection{Panels and stored scores}
The four collections give \zzn{} targets.
For GoEmotions (GE) \citep{go} we require three distinct voters and no flag marking an example very unclear.
A target is positive if at least two voters marked that category.
We retain all \zzgotargets{} categories, including neutral.
For HateXplain (HX) \citep{hate} we require three distinct annotators and take a majority after combining offensive and hateful judgments.
Only this abusive target enters the replay.
For EmpatheticDialogues (ED) \citep{ed} we take one situation description per conversation and its stated emotion, giving \zzedtargets{} binary targets.
For MELD \citep{meld} we use the utterance text and its recorded emotion, giving \zzmeldtargets{} targets.
We pool the supplied partitions for ED and MELD.
The four evaluation populations contain \zzgorecords{}, \zzhxrecords{}, \zzedrecords{} and \zzmeldrecords{} records, respectively.

We normalize text with Unicode NFKC, case folding and collapsed whitespace.
The high bit of the first byte of a SHA-256 digest of a fixed prefix and the normalized text determines training or evaluation membership.
A second prefix assigns training records to two folds.
The supplement supplies the exact prefixes, source digests and panel construction programs.
Equal normalized texts stay on the same side of each split.
Occurrences remain distinct within a split.
There is no speaker or episode separation requirement on MELD.
These are fixed curation populations with their own split rules.

\paragraph{Initial priority.}
Word features use unigrams and bigrams, and character features use length three through five within word boundaries.
Both TF--IDF representations use sublinear term frequency, minimum document frequency three, and vocabulary limits of $80{,}000$ and $120{,}000$, respectively.
The vocabulary and inverse document frequencies use only the texts allocated to fitting. For \cref{sec:replay} this excludes the calibration reserve. The earlier comparisons in \cref{app:original,app:rebuilt} use the full training split.
On GE and HX one ranker concatenates the two sparse representations and the other uses frozen all-MiniLM-L6-v2 features \citep{mini}, with a 128-token limit, masked mean pooling and unit normalization.
ED and MELD use separate word and character rankers.

For each target and representation we fit an $\ell_2$-penalized logistic regression with inverse penalty one.
Fitting each ranker on one training fold and scoring the other gives two out-of-fold logits per training record.
A second logistic regression fits the training outcomes to this pair of logits.
We apply this stack to the evaluation logits of the two rankers refit on all texts allocated to fitting.
Stack probabilities are clipped to $[10^{-4},1-10^{-4}]$.
Sorting by decreasing probability, with an archived identifier-based tie key, gives the initial order.
No replay answers enter training or calibration. The EmpatheticDialogues records use the situation and emotion fields of the Parquet redistribution identified in the supplement. We use no generated conversation text.

\paragraph{Additional rankers in the archived replay.}
On the same \zzreplacementtargets{} ED and MELD targets we separately pair each sparse ranker with MiniLM and fit a fresh stack for each pair.
The \zzrev{} resulting comparisons reuse the same answers.
We report them separately from the original panels.
When regenerating training logits, a software change also affected six evaluation positions in two MELD word rankings.
We retain the archived sparse rankings for the base-rank comparisons and use the regenerated logits to fit and apply the replacement stack.

\subsection{Acquisition and feedback}
Write $p_1\geq\cdots\geq p_n$ for the ordered Stack scores.
Let $s$ be the number of positives among $t$ inspected items.
The residual quota is $j=k-s$, and the unread pool has $m=n-t$ items.
Every procedure receives only its own requested answers.
The evaluator uses complete outcomes to score the final collections and to perform separate checks.

\paragraph{Policies with at most one batch.}
Free keeps the first $k$ records without inspection.
Top inspects the highest $b$ scores.
Uncertain takes the scores closest to $1/2$.
Disagree takes the largest absolute differences between the two reciprocal ranks, each given by $1/(60+r)$ for one-based rank $r$.
Marginal takes the $b$ largest values of the individual one-inspection gain
\[
 g_i=\begin{cases}
 (1-p_i)p_{k+1} & i\leq k,\\
 p_i(1-p_k) & i>k .
 \end{cases}
\]
These values use the original cut throughout.
Ties in these individual priorities follow the initial order.
Center takes a contiguous interval with $\lceil b/2\rceil$ items ending at rank $k$ and the rest immediately below the cut.
Random averages 128 uniformly sampled batches without replacement within a batch.
Its seed depends on the corpus, target index, quota fraction and budget fraction, and is shared across model revisions on the same target.

\paragraph{Joint fixed benchmark.}
Block optimizes the expected hit count of a single batch under independent Bernoulli outcomes with means $p_i$.
For a purchase $Q$, let $S_Q$ be its positive count and $P_Q(u)$ the sum of the first $u$ unread scores.
The objective is
\[
  \mathbb{E}\bigl[S_Q+P_Q(k-S_Q)\bigr].
\]
We evaluate length-$b$ blocks with zero through $k$ preceding items.
A later block can be shifted back to the cut without lowering the model objective.
The search shares products of Bernoulli generating polynomials across overlapping intervals, uses double precision and takes the first numerical maximum.
For the chosen batch we independently convolve its Bernoulli factors and evaluate the objective directly.
The optimality comparison is under the score model.
The historical answers need not follow it.

\paragraph{Sequential and two-round decisions.}
Pivot inspects unread rank $j$ and updates $j$ after each answer.
We independently replay the policy using unread rank $j+1$.
Half (called Two in the original replay files) first buys a Block for $\lfloor b/2\rfloor$ inspections and the original quota.
It then removes the purchased items and recomputes Block with the residual quota and remaining budget.
The first choice maximizes the value at that intermediate budget.
We make no claim of joint optimality across the two rounds.

\paragraph{Additional schedules in the archived replay.}
After inspecting the historical results we compared $R\in\{2,4,8\}$ rounds at $b=k$.
Round $u$ brings cumulative spending to $\lfloor ub/R\rfloor$.
For a group of $w$ purchases, Block recomputes the fixed optimizer on the unread pool.
Center buys the $L=\lceil w/2\rceil$ positions ending at current unread rank $j$, then the next $w-L$.
Frequency uses Center in the first round and then sets
$L=\lfloor ws/t+1/2\rfloor$ from all previously purchased labels.
Both rules project $L$ to the interval from $\max(0,w-m+j)$ to $\min(w,j)$.
Frequency estimates the local positive rate from a selected sample, so its use here is heuristic.
We also inspect $j$ and $j+1$ simultaneously in each round, using $j$ alone for an odd final purchase.
This paired implementation takes $\lceil b/2\rceil$ answer rounds.
A round includes receiving its answers, even for the last purchase.
We report number of rounds separately from number of labels.

\subsection{Diagnostics and interpretation}
\paragraph{Scale and order in the archived replay.}
At the primary setting we multiply all odds by $1/2$ or by $2$ and rerun Block.
The transformation $p\mapsto cp/(1+(c-1)p)$ preserves the initial order and hence the entire Pivot trajectory.
In a separate test we keep the sorted score vector and assign it to the reciprocal rank fusion order \citep{rrf} of the two component models, using offset 60 and the same tie key.
This changes which records occupy the positions.
We recompute Free, Block and Pivot with that order.
Extensions to the other two full-budget quotas are exploratory.
We also report the task mean absolute difference between Block's predicted and realized purchased positive rates.
Sampling variability and dependence can contribute to that discrepancy, so it cannot identify calibration error alone.

\paragraph{Model expectation and implementation checks.}
For Pivot the independent-score expectation can be computed by propagating probability mass over $t$, $s$ and the last answer.
Use a positive last answer by convention at $t=0$.
In one-based original ranks, the next queried position is $k-s$ after a positive and $k-s+t$ after a negative.
The next unread position beyond the current cut is $k-s+t+1$ in either case.
Starting from $\sum_{i=1}^k p_i$, add the probability mass of each negative transition times the score at that latter position.
This costs $O(b^2)$ operations and $O(b)$ working storage.
The score-free execution uses only the observed branch.
We compare both boundary choices and the paired schedule on every historical case, and independently compute when each extra hit first appears by scanning the recorded labels outward from the initial cut.
That last scan occurs only in evaluation.
Small synthetic tests enumerate all binary answer vectors and all fixed batches for selected settings through eight records.

\paragraph{Aggregation.}
Within each quota and budget we average hits and precision $H/k$ over targets with equal weights.
For comparator $M$, the signed difference is $\overline H_{\rm Pivot}-\overline H_M$.
The relative increment divides this difference by $\overline H_M-\overline H_{\rm Free}$ when positive.
We also count paired wins, ties and losses.
Our prewritten scale criterion requires a gain of at least one mean hit and at least $5\%$ of the comparator's increment over Free.
These thresholds summarize magnitude and imply no particular monetary cost or delay.
Where we show the strongest schedule at a fixed number of rounds, we maximize the observed group mean over the listed procedures, with a single procedure for the whole group.
This is a retrospective comparison.
The panels were known from earlier work, quotas share records and the replacements reuse targets.
We make no independence assumption across these comparisons.

\paragraph{Exploratory two-round sampling.}
We also test the randomized two-round rule at each full budget $b=k$.
Draw $t=\lceil b^{2/3}\rceil$ positions independently and uniformly with replacement from the $b$ ranks on either side of the initial cut.
Inspect each distinct sampled record once.
For each integer $x$ from $0$ through $b-t$, count sampled negatives within the nearest $x$ positions on the left and sampled positives within the nearest $b-t-x$ on the right, retaining draw multiplicities.
Maximize the smaller count, taking the floor of the midpoint of the first and last maximizers.
In the second round, inspect both corresponding prefixes, skipping known answers.
Spend any remaining budget on the nearest unread positions to the original cut, taking the left first at equal distance.
All these purchases are committed before the second response.
Use the same final collection rule as for Pivot.

We average \zzpilotrepeats{} repetitions per target and quota, using the same random positions across ranker revisions of a target.
We report the signed and absolute differences of each run from each deterministic comparator.
We distinguish the average within-target sample variance of hits from the sample variance of the \zzpilotrepeats{} group means.
The latter accounts for the shared draws across revisions.
Dividing it by \zzpilotrepeats{} and taking the square root gives a Monte Carlo standard error conditional on the fixed panels.
This measures simulation noise only.
The sampling comparison was added after the deterministic replay.

\clearpage
\section{Replay with a separate calibration sample}\label{app:recalibration}
Can a better one-batch buyer reduce the apparent benefit of waiting?
We reused the same evaluation answers in this exploratory comparison.
We assigned a quarter of the training texts in expectation to
calibration by a separate hash of normalized text. We trained the vocabulary,
base models and two-fold logistic stack on the rest. Within each target,
we fit four monotone maps on the reserved examples.
Temperature scaling multiplies the logit by a positive constant.
Platt scaling also fits an intercept \citep{guo17calibration}.
Beta calibration fits separate positive slopes on $\log p$ and
$-\log(1-p)$ and an intercept \citep{kull17beta}.
For these three fits we add half the sum of squared deviations of slopes
from one to the summed negative log likelihood.
The fourth map is isotonic regression.
We clip predictions to $[10^{-4},1-10^{-4}]$ and retain the initial order
even on plateaus. Each map changes the input to Block.
Free, Center and Pivot keep exactly the same decisions.

We chose Platt scaling as the primary calibration method before the sensitivity analysis. After examining the individual maps we added the Selected rule. For each target, choose the lowest pooled five-fold log loss on the reserve. Exact ties favor the first map in the order identity, Platt, temperature, isotonic and beta. Refit the chosen map on the entire reserve and apply it at both quotas. The same original order applies to all rows of \cref{tab:calibration,tab:joint}, including the unscaled baseline. The maps use no evaluation labels for fitting or per-target choice.

\begin{table}[!htbp]
\caption{Ranking fit on about three quarters of the training texts. Model and Replay give Pivot minus Block in mean hits for each scale. MAE is the mean absolute error of the model prediction of Block hits.}
\label{tab:calibration}\centering\small
\begin{tabular}{lrrrrrr}\toprule
&\multicolumn{3}{c}{5\% quota}&\multicolumn{3}{c}{1\% quota}\\
\cmidrule(lr){2-4}\cmidrule(lr){5-7}
Map & Model & Replay & MAE & Model & Replay & MAE\\\midrule
\rowsinput figs/scales.tex
\bottomrule\end{tabular}
\end{table}

\paragraph{What can be certified from a completed batch?}
Fix a buyer's random seed and transcript, including the returned set $S$.
For any completion $y$ of the unread labels, let $F(y)$ denote truthful
Pivot hits at the same budget. By the unit-increment property,
$F(y)-\sum_{i\in S}y_i$ is nonincreasing in each unread selected bit
and nondecreasing in each unread unselected bit. Its exact maximum is
therefore obtained by making the former zeros and the latter ones.
Reversing the assignment gives the minimum. Both completions reproduce
the transcript. With Selected at 5\%, the maximum is nonpositive on \zzboundnone{} targets and at most one on \zzbound{}.
This check needs only the purchased labels. It is available after the
purchase and cannot price a batch in advance.

\subsection{Paired comparisons at fixed ranks}\label{app:joint}
Every policy uses the same budget $b=k$, except the uninspected prefix. Pivot, Center and Frequency take the same actions on both scales. Grid chooses the first purchase by optimizing the expected value of the best continuation on the unread list. The contiguous grid requires completion of one of the original blocks and independently optimizes the first purchase under that restriction. Adding $g_*$ can improve model value yet lower recorded hits, as at 5\% on unscaled scores.

\begin{table}[!htbp]
\centering\small
\caption{Ranking fit on about three quarters of the training texts. Every contrast is Pivot minus the policy in that row. Model and Replay are mean gaps. Total sums the replay gaps and W/T/L counts Pivot wins, ties and losses across targets.}
\label{tab:joint}
\setlength{\tabcolsep}{4pt}
\begin{tabular}{llrrrrrrrr}\toprule
&&\multicolumn{4}{c}{Unscaled}&\multicolumn{4}{c}{Selected}\\
\cmidrule(lr){3-6}\cmidrule(lr){7-10}
Quota & Policy & Model & Replay & Total & W/T/L & Model & Replay & Total & W/T/L\\\midrule
\rowsinput figs/pairedscale.tex
\bottomrule\end{tabular}
\end{table}

At 5\%, recalibrating Block yields \zzjointwonfive{} wins, \zzjointtiedfive{} ties and \zzjointlostfive{} losses against unscaled Block. The \zzennfive{} targets with at least $k$ positives account for \zzennetfive{} of the \zzjointnetfive{} net additional hits. At 1\% the win, tie and loss counts are \zzjointwonone{}, \zzjointtiedone{} and \zzjointlostone{}. The group with at least $k$ positives includes \zzennone{} targets and accounts for the entire change. These groups require all labels and cannot guide purchases. The concentration also differs by corpus (\cref{tab:corpora}).

\begin{table}[!htbp]
\centering\small
\caption{Recorded totals by corpus with the same ranks as \cref{tab:joint}. Unscaled and Selected give total Pivot hits minus Block hits. Gain is the change in Block hits after calibration. The last columns give total Grid hits minus Half hits and Grid wins, ties and losses on Selected scores.}
\label{tab:corpora}
\begin{tabular}{llrrrrrr}\toprule
&&&\multicolumn{3}{c}{One batch}&\multicolumn{2}{c}{Two batches}\\
\cmidrule(lr){4-6}\cmidrule(lr){7-8}
Quota & Corpus & Targets & Unscaled & Selected & Gain & Grid $-$ Half & W/T/L\\\midrule
\rowsinput figs/corpora.tex
\bottomrule\end{tabular}
\end{table}

\subsection{Can predicted gaps guide a decision to wait?}
For each target compute the independent expectation of Pivot hits minus Block hits before inspection. Group the observed differences by this forecast (\cref{tab:signals}). For an illustrative decision, charge one hit for the entire switch from Block to Pivot. Use Pivot only when the predicted gap strictly exceeds one. The recorded net gain over always using Block is the sum of the observed gaps minus one per switch. The thresholds were chosen after inspecting the replay. Only a few targets cross the upper threshold, and the two quotas reuse the same records. A single observed difference cannot identify the expected advantage for a target.

\begin{table}[!htbp]
\centering\small
\caption{Ranking and scores of \cref{tab:joint}. Each forecast group gives target count and mean replay gap. Above counts replay gaps larger than one. Both counts targets above one in both model and replay. Net gives total hits after charging for delay relative to always using Block, switching on the forecast or on every target.}
\label{tab:signals}
\setlength{\tabcolsep}{4pt}
\begin{tabular}{llrrrrrrr}\toprule
&&\multicolumn{3}{c}{Predicted Pivot minus Block}&\multicolumn{2}{c}{Targets}&\multicolumn{2}{c}{Net}\\
\cmidrule(lr){3-5}\cmidrule(lr){6-7}\cmidrule(lr){8-9}
Quota & Scale & $\le0.1$ & $(0.1,1]$ & $>1$ & Above & Both & Forecast & All\\\midrule
\rowsinput figs/signals.tex
\bottomrule\end{tabular}
\end{table}

\clearpage
\section{Earlier replays using all training records}
Both comparisons reuse the evaluation records in \cref{sec:replay}. Each fits its ranker on the full training split. We compare methods only within each fit.

\subsection{Archived rankings}\label{app:original}
At the planned 5\% quota, Block improves on Free by \zzblgain{} hits and Pivot adds \zzdelta{} hit. This is \zzincrement\% of Block's gain, short of the planned 5\%. Top finds the most positives among the inspected items but returns \zztoplost{} fewer positives than Pivot. At 1\%, Pivot gains \zzabove\% of Block's improvement over Free, yet Center now outperforms Block. Relative to Center's gain, the increment falls to \zzother\%.

Three GoEmotions targets, admiration, love and neutral, contribute \zzthree{} of the \zznet{} net additional hits at 5\%. A tie in hits can mask a change in membership. Only \zzsame{} of \zzn{} final selections are identical for Pivot and Block (\cref{tab:local}). The model overpredicts Block by \zzexcess{} hits on average, of which \zzbuyerr{} comes from purchased items and \zzunread{} from the residual contribution of unread items. The latter includes changes in available slots.

\begin{table}[!htbp]
\caption{Archived full-training rankings at the 5\% quota. Gap is Pivot minus the row in mean hits. Precision in percent. See \cref{app:probe-replay} for definitions.}
\centering\small
\begin{tabular}{lrrrrr}\toprule
Policy & Positives bought & Hits & Precision & Gap & Pivot W/T/L\\\midrule
\rowsinput figs/main.tex
\bottomrule\end{tabular}
\end{table}
\begin{table}[!htbp]
\caption{Archived full-training rankings (Base) and replacement rankers (Repl.). $q$ is the spending fraction of $k$, rounded up. Max is the hindsight ceiling. The next two columns show Pivot minus Block in mean precision points and as a percentage of Block's mean incremental hits over Free. The last column is the model-implied difference in hits.}
\centering\small\setlength{\tabcolsep}{3.5pt}
\begin{tabular}{lrrrrrrrrrrrr}\toprule
Group & Quota & $q$ & Mean $b$ & Free & Block & Half & Pivot & Max & pp & Rel.\ \% & W/T/L & Model \\\midrule
\rowsinput figs/grid.tex
\bottomrule\end{tabular}
\end{table}
\begin{table}[!htbp]
\caption{Archived rankings and replacements. Mean hits at full budget by schedule. Subscripts count batches. B, C and F denote Block, Center and Frequency.}
\centering\footnotesize\setlength{\tabcolsep}{2.1pt}
\begin{tabular}{lrrrrrrrrrrrrr}\toprule
Panel & Quota & B$_1$ & B$_2$ & B$_4$ & B$_8$ & C$_1$ & C$_2$ & C$_4$ & C$_8$ & F$_2$ & F$_4$ & F$_8$ & Pivot\\\midrule
\rowsinput figs/details.tex
\bottomrule\end{tabular}
\end{table}
\begin{table}[!htbp]
\caption{Archived rankings and replacements. Uniform pilot. Draws include repeated positions, Paid counts distinct first-round probes, SE measures Monte Carlo error on these panels. Last four columns give mean hits for comparison.}
\centering\small\setlength{\tabcolsep}{4pt}
\begin{tabular}{lrrrrrrrrr}\toprule
Panel & Quota & Draws & Paid & Pilot & SE & Center$_2$ & Frequency$_2$ & Block$_2$ & Pivot\\\midrule
\rowsinput figs/pilot.tex
\bottomrule\end{tabular}
\end{table}
\begin{table}[!htbp]
\caption{Archived full-training rankings at 5\%. All targets with different final hits for Pivot and Block. Diff.\ is Pivot minus Block. Moved counts Pivot selections absent from Block. Model is the expected difference at the supplied probabilities. All other targets tie in actual hits, potentially with different selections.}
\label{tab:local}
\centering\small
\begin{tabular}{llrrrrrrrr}\toprule
Source & Target & $k$ & Free & Block & Half & Pivot & Diff. & Moved & Model \\\midrule
\rowsinput figs/local.tex
\bottomrule\end{tabular}
\end{table}

\begin{figure}[!htbp]
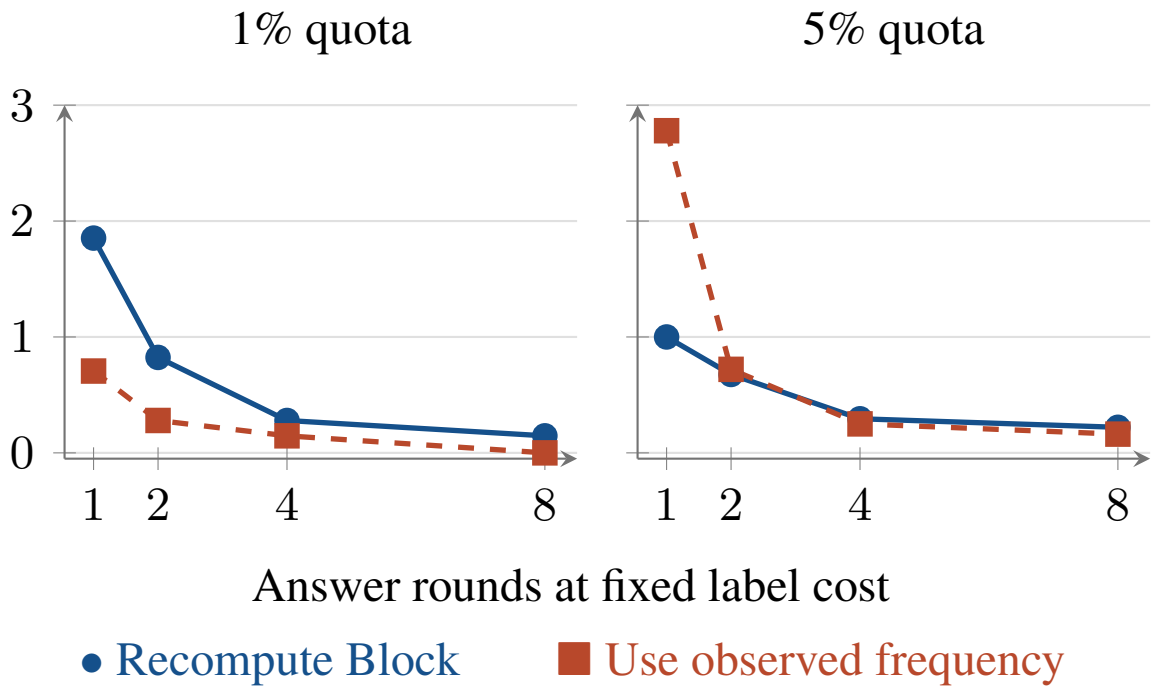

\centering
\begin{tikzpicture}
\pgfplotsset{shortfall/.style={width=.29\columnwidth,height=3.92cm,
tick label style={font=\footnotesize},title style={font=\small},title={#1},
axis lines=left,axis line style={black!55},ymajorgrids,grid style={black!12},
xmin=.55,xmax=8.5,ymin=-.05,ymax=3,
xtick={1,2,4,8},ytick={0,1,2,3},mark size=1.9pt}}
\begin{axis}[shortfall={1\% quota},name=one]
\input{figs/one}
\end{axis}
\begin{axis}[at={(one.east)},anchor=west,xshift=4mm,shortfall={5\% quota},yticklabels={}]
\input{figs/five}
\end{axis}
\end{tikzpicture}

{\footnotesize Answer rounds at fixed label cost}\\[2pt]
{\small\textcolor{deepblue}{$\bullet$ Recompute Block}\qquad\textcolor{brick}{$\blacksquare$ Use observed frequency}}
\caption{Archived full-training ranking. Mean hits below Pivot. At one round the frequency rule starts with Center. At later rounds it splits each new batch using the fraction positive so far. The stronger one-round baseline depends on the quota.}
\label{fig:real}
\end{figure}
\paragraph{Few rounds.}
The gap often falls quickly (\cref{fig:real}). At 5\%, eight rounds using only the observed frequency finish within \zzfgap{} mean hits of Pivot. Exact matching by pairs takes \zzpair{} rounds on average. The uniform pilot trails two-round Frequency in all six groups. These schedules are exploratory.

\clearpage
\subsection{Reconstructed rankings}\label{app:rebuilt}
For the planned two-batch comparison, we rebuilt the ranker on all training texts. The same training procedure on an A100 reproduced the recorded answers exactly but changed some scores and ranks. Across both quotas and the shared policies, one target's Block count at 5\% differed by one extra hit, for admiration. The baselines in \cref{tab:rebuild} use the new ranks for every policy.

\paragraph{Did Grid recover half the gap?}
The plan required recovering at least half the total difference between Pivot and Block at each quota. Grid recovered \zzrecoveryfive{} of \zztotalfive{} hits (\zzfractionfive\%) at 5\% and \zzrecoveryone{} of \zztotalone{} (\zzfractionone\%) at 1\%. Neither reached half or one additional mean hit. Half outperformed Grid at both quotas despite its lower model value.

\begin{table}[!htbp]
\centering\small
\caption{Uncalibrated reconstruction fit on all training texts. Hits is the observed mean. Each gap is Pivot minus the row. Model and Replay are mean gaps, Total sums the observed gaps and W/T/L counts Pivot wins, ties and losses.}
\label{tab:rebuild}
\begin{tabular}{llrrrrr}\toprule
Quota & Policy & Hits & Model & Replay & Total & W/T/L\\\midrule
\rowsinput figs/comparison.tex
\bottomrule\end{tabular}
\end{table}

\paragraph{Transferring the maps.}
We also apply the maps learned in \cref{app:recalibration} to the reconstructed scores. The same calibration maps now act on a different fit. The ranking here uses all training texts, including those reserved for the map in the other experiment. Transferring beta calibration reduces the 5\% gap for admiration from \zzadmraw{} hits to \zzadmbeta{} hit. The comparison cannot separate the effects of training size, dependence and remaining errors in the probabilities.

\begin{table}[!htbp]
\caption{Maps transferred to the reconstructed full-training ranking of \cref{tab:rebuild}. Model and Replay give Pivot minus Block in mean hits. MAE is the mean absolute prediction error for Block hits.}
\label{tab:transfer}\centering\small
\begin{tabular}{lrrrrrr}\toprule
&\multicolumn{3}{c}{5\% quota}&\multicolumn{3}{c}{1\% quota}\\
\cmidrule(lr){2-4}\cmidrule(lr){5-7}
Map & Model & Replay & MAE & Model & Replay & MAE\\\midrule
\rowsinput figs/transfer.tex
\bottomrule\end{tabular}
\end{table}

\end{document}